%% file: main.tex
\documentclass[10pt,twocolumn,letterpaper]{article}

\PassOptionsToPackage{table}{xcolor}
\usepackage[pagenumbers]{cvpr}
\usepackage{multirow}

\definecolor{cvprblue}{rgb}{0.21,0.49,0.74}
\usepackage[pagebackref,breaklinks,colorlinks,allcolors=cvprblue]{hyperref}
\title{Coverage-Driven Primitive Activation for Superquadric Decomposition}

\author{
Gilhan Park \quad Tae-Young Kim \quad Sanghoon Han \quad Jae-Pil Heo\thanks{Corresponding author.}\\
Sungkyunkwan University, Suwon, South Korea
}

\begin{document}
\maketitle
\input{sec/0_abstract}
\input{sec/1_intro}
\input{sec/2_related_work}
\input{sec/3_Method}
\input{sec/4_Experiments}
\input{sec/5_conclusion}

{
    \small
    \bibliographystyle{ieeenat_fullname}
    \bibliography{main}
}
\newpage
\input{sec/X_suppl}

\end{document}

%% file: sec/0_abstract.tex
\begin{abstract}
Superquadric decomposition abstracts a 3D object into a compact set of superquadric primitives and provides an interpretable representation for robotics and controllable generation.
To keep the decomposition compact, recent feed-forward methods predict an existence probability for each primitive and remove primitives under a sparsity regularization.
However, the sparsity regularization does not consider whether the region of a removed primitive remains covered by the other primitives.
As a result, primitives representing actual object parts can be removed, which leaves regions uncovered or makes neighboring primitives extend over these regions.
Moreover, the geometry of a removed primitive is effectively no longer updated, so the missing regions are hard to recover.
To address these limitations, we propose CoverSQ, a superquadric decomposition framework that derives compactness directly from coverage.
Specifically, coverage-driven activation keeps each primitive active according to how much the coverage degrades when the primitive is deactivated.
Furthermore, instead of removing the inactive primitives, Residual-Complementary Learning (RCL) trains them on the residual regions that the active primitives leave uncovered, so that the inactive primitives can recover these regions and be reactivated.
Experiments show that our framework achieves state-of-the-art accuracy with fewer primitives among feed-forward superquadric decomposition methods and generalizes to out-of-category objects and real-world scenes.
Code will be available at \url{https://github.com/GilhanPark/CoverSQ}.
\end{abstract}

%% file: sec/1_intro.tex
\section{Introduction}
\label{sec:intro}
\input{figure/1_figure}
3D shape abstraction decomposes an object into a compact set of volumetric primitives~\cite{cuboid,sq, adaptive_cuboid}, providing an interpretable representation for robotic grasping~\cite{grasping_sq}, path planning~\cite{sq_path_planning}, and controllable generation and editing~\cite{superdec,prox_e, shapeassembly}.
Among these primitives, superquadrics~\cite{sq1981} are widely used because a superquadric represents diverse shapes with few parameters.
With superquadrics as primitives, the key challenge is to reconstruct an object accurately with as few primitives as possible, which requires determining the geometry of each primitive and which primitives are needed. \looseness=-1

Recent superquadric decomposition methods~\cite{superdec,superflex} use feed-forward networks that predict the primitives of objects from diverse categories in a single forward pass.
Because the required number of primitives varies across objects, these methods predict a fixed number of primitives and decide whether each is kept or removed through an existence probability.
For compactness, this probability is trained under a sparsity regularization that keeps fewer primitives.

However, the sparsity regularization does not consider whether the region of a removed primitive remains covered by the other primitives.
As a result, primitives representing actual object parts can be removed, which leaves those regions uncovered or makes neighboring primitives extend over them to compensate, \ie, neighbor distortion (Fig.~\ref{fig:fig1}(a)).
In both cases, the primitives no longer represent the actual object parts, compromising interpretability and leading to a sharp increase in the reconstruction error.
Furthermore, once a primitive is removed, its geometry is effectively no longer updated by the reconstruction objective, so the missing region is not recovered~(Fig.~\ref{fig:fig1}(b)).
These limitations show that achieving compactness without degrading the reconstruction requires considering the coverage, namely how well the kept primitives cover the object.
Moreover, a primitive should be deactivated rather than removed so that the primitive can return to recover the missing region.
A deactivated primitive is excluded from the decomposition, but its geometry is still updated to cover the regions that the active primitives leave uncovered. \looseness=-1

To this end, we propose CoverSQ, a superquadric decomposition framework with two components.
We introduce \emph{coverage-driven activation}, which determines the active primitives based on the loss of coverage caused by deactivating each primitive.
A primitive is therefore deactivated only when the remaining primitives cover its region, so every active primitive is necessary to cover the object.
The decomposition thus becomes compact without uncovered regions or neighbor distortion (Fig.~\ref{fig:fig1}(a)).

However, because coverage-driven activation is applied while the primitives are still being learned, a necessary primitive can be deactivated before being sufficiently refined.
Without further supervision, this primitive would stay unrefined and, like a removed primitive, fail to recover its region.
We therefore propose \emph{Residual-Complementary Learning}~(RCL), which trains the inactive primitives on the residual regions that the active primitives leave uncovered.
When an inactive primitive covers such a region, coverage-driven activation reactivates the primitive, allowing the decomposition to recover the region (Fig.~\ref{fig:fig1}(b)).

Both components are built on a feed-forward network that predicts only the geometry of the primitives.
Because compactness follows from the coverage of this geometry, the training objective needs no sparsity regularization and thus no weight between reconstruction and sparsity.
To keep this geometry accurate in training, we further design how the primitives are initialized and how the reconstruction error is measured.
As a result, our framework is trained stably from scratch in a single stage, whereas a prior method~\cite{superflex} is initialized from a pretrained model~\cite{superdec}.

To summarize, our main contributions are as follows.
\begin{enumerate}
\item We introduce coverage-driven activation, which activates the necessary primitives by the coverage lost when each primitive is deactivated and yields compact decompositions that preserve object parts.

\item We propose Residual-Complementary Learning (RCL), which trains the inactive primitives on the regions left uncovered by the active primitives so that the inactive primitives recover these regions and are reactivated.

\item Our framework achieves state-of-the-art accuracy with fewer primitives among feed-forward methods, generalizes to out-of-category objects and real-world scenes, and yields primitives that are directly usable for downstream applications such as manipulation.

\end{enumerate}

%% file: figure/1_figure.tex
\begin{figure}[t]
    \centering
    \includegraphics[width=0.48\textwidth]{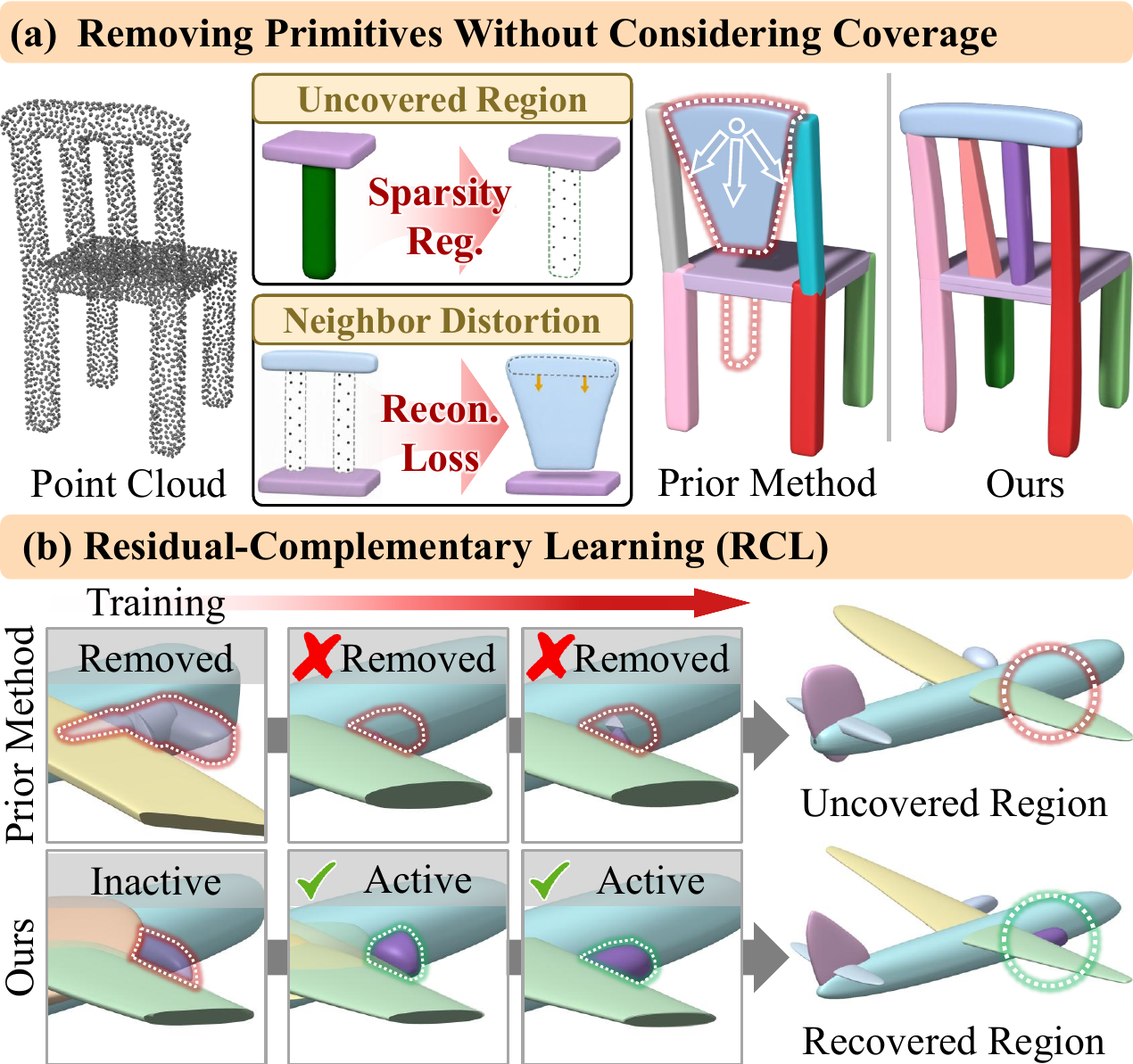}
    \caption{
\textbf{Limitations of prior methods addressed by coverage-driven activation and RCL.}
(a)~The sparsity regularization in prior methods~\cite{superdec,superflex} removes primitives without considering the coverage.
The part is then left uncovered, as in the leg, or the reconstruction loss extends a neighboring primitive over the part, as in the backrest.
Coverage-driven activation keeps the primitives for these parts active.
(b) In prior methods, the geometry of a removed primitive is effectively no longer updated, so the missing region remains uncovered throughout training.
In our framework, RCL trains the inactive primitive on the uncovered region until the primitive is reactivated and recovers the region.
}
    \label{fig:fig1}
\end{figure}

%% file: sec/2_related_work.tex
\section{Related Work}
\label{sec:related_work}
\input{figure/2_figure}
\subsection{Scene-level Decomposition}
Neural Radiance Fields (NeRF)~\cite{nerf} and 3D Gaussian Splatting (3DGS)~\cite{3dgs} enable photorealistic scene reconstruction and novel view synthesis.
However, these representations do not explicitly decompose a scene into objects and parts, which makes manipulating individual components difficult.
To address this limitation, Object-NeRF~\cite{object} and UDC-NeRF~\cite{dcnerf} introduce object-compositional radiance fields, while Gaussian Grouping~\cite{gaussian_grouping} and SAGA~\cite{saga} segment 3D Gaussians into individual objects. Although these approaches separate scene components, the resulting objects are still represented by radiance fields or collections of Gaussians. Such separation alone does not provide a compact abstraction of each object's geometry, which has motivated primitive-based representations~\cite{dbw,gaussianblock,superdec}.

\subsection{Superquadric-Based Shape Abstraction}
Superquadrics have long been studied as compact geometric primitives~\cite{sq1981,sq}, and global deformations further enhance the expressiveness of superquadrics~\cite{global_deform1990}.
Optimization-based methods fit superquadrics to point clouds~\cite{ems, bayes_sq}, signed distance fields~\cite{marching}, meshes~\cite{lightsq, superfrusta}, or multi-view images~\cite{dbw}.
However, these methods require a costly optimization for each input.
In contrast, learning-based methods~\cite{sq,csa,lmp,neural_parts, learning_sq} directly predict primitives for faster inference but typically rely on category-specific training.

To address this limitation, a recent method~\cite{superdec} introduces a category-agnostic Transformer that jointly predicts superquadric geometry, point-to-primitive assignments, and existence probabilities, followed by an optimization-based refinement.
A subsequent method~\cite{superflex} improves reconstruction accuracy through joint volumetric and surface losses and enhances geometric expressiveness with bending and tapering deformations~\cite{sq_deform_1984}.
Both methods obtain compact decompositions by learning the existence probability, which is supervised by the number of points assigned to each primitive, under a sparsity regularization~\cite{sq,csa}.
However, this learning does not assess whether the region of a removed primitive remains covered, and the geometry of a removed primitive is effectively no longer updated.
In contrast, our framework deactivates primitives according to the coverage instead of removing them and continues to train the inactive primitives to complement the active primitives.

%% file: figure/2_figure.tex
\begin{figure*}
    \centering
    \includegraphics[width=1.0\textwidth]{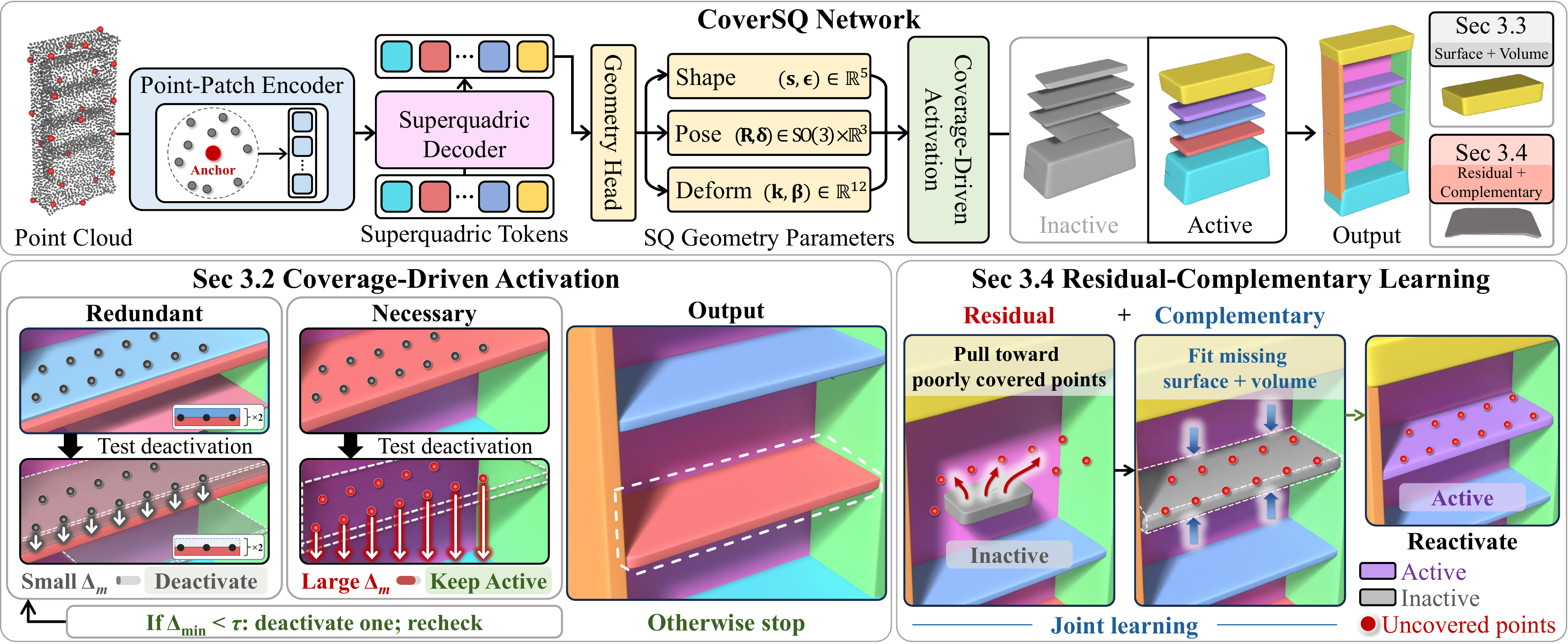}
    \vspace{-0.5cm}
        \caption{
    \textbf{Overview of CoverSQ.}
    \textbf{Top:} The network predicts the geometry of all primitives, and coverage-driven activation divides them into active and inactive primitives, trained with surface--volume reconstruction and RCL, respectively.
    \textbf{Bottom left:} Coverage-driven activation tests the deactivation of each primitive. A redundant primitive leaves the input points covered by the other primitives (small~$\Delta_m$) and is deactivated, whereas a necessary primitive leaves a region uncovered (large~$\Delta_m$) and stays active. One primitive is deactivated at a time until $\Delta_{\min}\geq\tau$ (Sec.~\ref{subsec:Geometry-Driven Selection}).
    \textbf{Bottom right:} RCL jointly applies a residual term, which pulls an inactive primitive toward poorly covered points, and a complementary term, which fits it to the missing surface and volume, so that it is reactivated (Sec.~\ref{subsec:Residual-Complementary Learning (RCL)}).
}
\vspace{-0.2cm}
\label{fig:fig2}
\end{figure*}

%% file: sec/3_Method.tex
\section{Method}
\label{sec:Method}
Our goal is to decompose an object into a compact set of superquadric primitives that reconstruct the object accurately (Fig.~\ref{fig:fig2}).
To this end, a feed-forward network predicts only the geometry of a fixed number of primitives (Sec.~\ref{subsec:Deformable Superquadric and Prediction}), and coverage-driven activation determines which primitives are active based on this geometry (Sec.~\ref{subsec:Geometry-Driven Selection}).
The active primitives are trained with a surface--volume reconstruction loss (Sec.~\ref{subsec:Surface-Volume Reconstruction}), while Residual-Complementary Learning (RCL) trains the inactive primitives on the residual regions that the active primitives leave uncovered (Sec.~\ref{subsec:Residual-Complementary Learning (RCL)}).
\subsection{Deformable Superquadrics and Prediction}
\label{subsec:Deformable Superquadric and Prediction}
A superquadric~\cite{sq1981} is defined in a canonical space by the implicit function
\begin{equation}
F(x,y,z)=\left(\left|\frac{x}{s_x}\right|^{\frac{2}{\epsilon_2}}+\left|\frac{y}{s_y}\right|^{\frac{2}{\epsilon_2}}\right)^{\frac{\epsilon_2}{\epsilon_1}}+\left|\frac{z}{s_z}\right|^{\frac{2}{\epsilon_1}} ,
\label{eq:implicit}
\end{equation}
where the scales $\mathbf{s}=(s_x,s_y,s_z)\in\mathbb{R}^3$ determine the size along each axis and the exponents $\boldsymbol{\epsilon}=(\epsilon_1,\epsilon_2)\in\mathbb{R}^2$ change the shape from box-like to ellipsoidal.
A point $(x,y,z)$ lies inside the superquadric if $F<1$ and on the surface if $F=1$.
Following a prior method~\cite{superflex}, we deform the superquadric by tapering and bending~\cite{sq_deform_1984} with parameters $\mathbf{k}$ and $\boldsymbol{\beta}$, and then place the deformed superquadric in the world space with a rotation $\mathbf{R}\in SO(3)$ and a translation $\mathbf{t}\in\mathbb{R}^3$.
With this parameterization,
our network predicts a set of $M$ such primitives $\mathcal{P}=\{p_m\}_{m=1}^{M}$, and the primitive $p_m$ has the parameters $\Theta_m=(\mathbf{s}_m,\boldsymbol{\epsilon}_m,\mathbf{t}_m,\mathbf{R}_m,\mathbf{k}_m,\boldsymbol{\beta}_m)$.

\noindent\textbf{Overall framework.}
Given a point cloud $\mathcal{X}=\{\mathbf{x}_i\}_{i=1}^{N}$ of points $\mathbf{x}_i\in\mathbb{R}^3$ on the object surface, a point-patch encoder~\cite{pointmae} embeds local patches of $\mathcal{X}$ as patch tokens.
A decoder~\cite{detr} then updates $M$ learnable superquadric tokens by attending to the patch tokens, and a geometry head maps the $m$-th superquadric token to $\Theta_m$.
The network thus predicts the geometry of all $M$ primitives in a single forward pass without an existence predictor.
We further anchor each superquadric token at an input point selected by farthest point sampling (FPS)~\cite{pointnet++}.
FPS selects one anchor $\mathbf{a}_m\in\mathcal{X}$ for each primitive $p_m$, and we add the positional embedding of $\mathbf{a}_m$ to the $m$-th superquadric token and predict the translation as $\mathbf{t}_m=\mathbf{a}_m+\boldsymbol{\delta}_m$, where $\boldsymbol{\delta}_m$ is the offset from this anchor~\cite{3detr}.
The primitives thus start spread over the object, a good initialization for training from scratch. \looseness=-1

\noindent\textbf{Point-to-primitive distance.}
We define the distance between an arbitrary point $\mathbf{q}\in\mathbb{R}^3$ and a primitive $p_m$ as the signed Euclidean distance to the primitive surface,
\begin{equation}
d^{*}_m(\mathbf{q})=\sigma_m(\mathbf{q})\min_{\mathbf{y}\in\partial\Omega_m}\|\mathbf{q}-\mathbf{y}\|_2 ,
\label{eq:distance}
\end{equation}
where $\Omega_m\subset\mathbb{R}^3$ is the region occupied by $p_m$ and $\partial\Omega_m$ is the surface of this region, so the minimizer $\mathbf{y}$ is the surface point nearest to $\mathbf{q}$, and the sign $\sigma_m(\mathbf{q})$ is $-1$ if $\mathbf{q}\in\Omega_m$ and $+1$ otherwise.
For a deformed superquadric, the minimization in Eq.~\eqref{eq:distance} has no closed-form solution.
We therefore start from the closest sampled surface point~\cite{superdec} and refine this point toward the minimizer of Eq.~\eqref{eq:distance} with a few Gauss--Newton steps~\cite{numerical_optimization}.
We denote the approximation by $d_m(\mathbf{q})$.  \looseness=-1

\subsection{Coverage-Driven Activation}
\label{subsec:Geometry-Driven Selection}
We determine the active primitives from the predicted geometry $\{\Theta_m\}_{m=1}^{M}$, keeping a primitive active according to how much the coverage of the object degrades without the primitive.
For any non-empty subset $\mathcal{P}'\subseteq\mathcal{P}$, we define the coverage error as the mean distance from the input points to the nearest primitive surface in $\mathcal{P}'$,
\begin{equation}
E(\mathcal{P}')=\frac{1}{Nr}\sum_{i=1}^{N}\min_{p_m\in\mathcal{P}'}|d_m(\mathbf{x}_i)| ,
\label{eq:error}
\end{equation}
where $r=\big(\frac{1}{N}\sum_{i=1}^{N}\|\mathbf{x}_i-\boldsymbol{\mu}\|_2^2\big)^{1/2}$ is the root-mean-square distance from the input points to their centroid $\boldsymbol{\mu}$, which represents the size of the object.
Normalizing the distances by $r$ makes $E$ independent of this size, so a single threshold applies to all objects.
We then define $\bar{\mathcal{P}}\subseteq\mathcal{P}$ as the set of active primitives and the coverage contribution of a primitive $p_m\in\bar{\mathcal{P}}$ as the increase of this error when $p_m$ is deactivated, \looseness=-1
\begin{equation}
\Delta_m(\bar{\mathcal{P}})=E(\bar{\mathcal{P}}-\{p_m\})-E(\bar{\mathcal{P}}) ,
\label{eq:effect}
\end{equation}
where $\bar{\mathcal{P}}-\{p_m\}$ is the set $\bar{\mathcal{P}}$ without $p_m$.
The contribution is thus small if the other primitives already cover the region of $p_m$ and large if $p_m$ alone covers an object part.

Because the contribution of a primitive depends on the other active primitives, we deactivate one primitive at a time.
Starting from $\bar{\mathcal{P}}=\mathcal{P}$, we repeat a deactivation step that (i) computes the contribution $\Delta_m(\bar{\mathcal{P}})$ of every primitive in the current $\bar{\mathcal{P}}$, (ii) finds the primitive $p_{\min}$ with the smallest contribution $\Delta_{\min}(\bar{\mathcal{P}})$, and (iii) deactivates $p_{\min}$ if this contribution is below a threshold $\tau>0$,
\begin{equation}
\begin{aligned}
p_{\min}&\in\operatorname*{arg\,min}_{p_m\in\bar{\mathcal{P}}}\Delta_m(\bar{\mathcal{P}}) ,\\
\bar{\mathcal{P}}&\leftarrow\bar{\mathcal{P}}-\{p_{\min}\}\quad\text{if}\;\;\Delta_{\min}(\bar{\mathcal{P}})<\tau .
\end{aligned}
\label{eq:removal}
\end{equation}
The procedure stops once the smallest contribution is not below $\tau$ or a single primitive remains, and the final $\bar{\mathcal{P}}$ and $\hat{\mathcal{P}}=\mathcal{P}-\bar{\mathcal{P}}$ are the sets of active and inactive primitives, respectively.
A primitive is therefore deactivated only when the remaining primitives already cover its region, so the decomposition becomes compact without losing object parts.
Since the activation is recomputed from all $M$ primitives at every training iteration, a primitive deactivated at one iteration can be reactivated at a later iteration.

\subsection{Surface--Volume Reconstruction}
\label{subsec:Surface-Volume Reconstruction}
To reconstruct the object with the active primitives $\bar{\mathcal{P}}$, we train them with a reconstruction loss that combines surface alignment and volumetric consistency.
We define the union of the primitives in a subset $\mathcal{P}'\subseteq\mathcal{P}$ by the minimum of their signed distances, \looseness=-1
\begin{equation}
\phi_{\mathcal{P}'}(\mathbf{q})=\min_{p_m\in\mathcal{P}'}d_m(\mathbf{q}) ,
\label{eq:union}
\end{equation}
which is negative if $\mathbf{q}$ lies inside the union and positive outside.
For the volumetric consistency, we penalize the object volume that the union misses ($\mathrm{FN}$) and the volume that the union covers outside the object ($\mathrm{FP}$),
\begin{equation}
\begin{aligned}
\mathrm{FN}(\mathcal{P}')&=\mathbb{E}_{\mathbf{q}\sim\mathcal{Q}_{\mathrm{in}}}\!\left[c\Big(\frac{1}{2}+\frac{\phi_{\mathcal{P}'}(\mathbf{q})}{2\rho(\mathbf{q})}\Big)^{2}\right],\\
\mathrm{FP}(\mathcal{P}')&=\frac{1-v}{v}\,\mathbb{E}_{\mathbf{q}\sim\mathcal{Q}_{\mathrm{out}}}\!\left[c\Big(\frac{1}{2}-\frac{\phi_{\mathcal{P}'}(\mathbf{q})}{2\rho(\mathbf{q})}\Big)^{2}\right],
\end{aligned}
\label{eq:fnfp}
\end{equation}
where the query points $\mathbf{q}$ are sampled from the regions $\mathcal{Q}_{\mathrm{in}}$ inside and $\mathcal{Q}_{\mathrm{out}}$ outside the object, $\rho(\mathbf{q})$ is the distance from $\mathbf{q}$ to the object surface, and $c(\cdot)=\min\{1,\max\{0,\cdot\}\}$ clips its argument to $[0,1]$.
The two expectations average soft indicators that an inside query point is not covered ($\phi_{\mathcal{P}'}(\mathbf{q})>0$) and that an outside query point is covered ($\phi_{\mathcal{P}'}(\mathbf{q})<0$), respectively.
The factor $(1-v)/v$, where $v$ is the fraction of the sampled region inside the object, normalizes $\mathrm{FP}$ by the object volume, as in $\mathrm{FN}$.
The reconstruction loss sums a surface term and a volume term,
\begin{equation}
\mathcal{L}_{\mathrm{rec}}(\mathcal{P}')=\frac{1}{N}\sum_{i=1}^{N}|\phi_{\mathcal{P}'}(\mathbf{x}_i)|+\frac{\mathrm{FN}(\mathcal{P}')+\mathrm{FP}(\mathcal{P}')}{1+\mathrm{FP}(\mathcal{P}')} ,
\label{eq:rec}
\end{equation}
where the surface term pulls the surface of the union onto the input points, penalizing any input point that is not on this surface, and the volume term is a differentiable surrogate of $1-\mathrm{IoU}$ between the union and the object.
The active primitives are trained with $\mathcal{L}_{\mathrm{rec}}(\bar{\mathcal{P}})$.

\subsection{Residual-Complementary Learning (RCL)}
\label{subsec:Residual-Complementary Learning (RCL)}
Since coverage-driven activation is applied while the primitives are still being learned, a necessary primitive that is not yet refined has a small coverage contribution and can be deactivated.
As $\mathcal{L}_{\mathrm{rec}}(\bar{\mathcal{P}})$ does not depend on the inactive primitives $\hat{\mathcal{P}}$, this primitive would receive no direct geometric supervision to recover the region.
RCL therefore trains the inactive primitives to cover the regions that the active primitives leave uncovered, using a complementary term and a residual term (Fig.~\ref{fig:fig2}, bottom right).

\noindent\textbf{Complementary term.}
This term is the reconstruction loss of all primitives with the active primitives fixed,
\begin{equation}
\mathcal{L}_{\mathrm{comp}}=\mathcal{L}_{\mathrm{rec}}\big(\mathrm{sg}(\bar{\mathcal{P}})\cup\hat{\mathcal{P}}\big) ,
\label{eq:comp}
\end{equation}
where $\mathrm{sg}(\bar{\mathcal{P}})$ denotes the active primitives with the stop-gradient operation $\mathrm{sg}(\cdot)$ applied to their parameters, so only the inactive primitives receive the gradient of this term.
An inactive primitive therefore lowers $\mathcal{L}_{\mathrm{comp}}$ by covering the surface or volume that the active primitives miss.

\input{table/Shapenet}
\noindent\textbf{Residual term.}
However, through the minimum in Eq.~\eqref{eq:union}, a point in $\mathcal{L}_{\mathrm{comp}}$ gives a gradient only to the primitive with the smallest signed distance, so a poorly covered input point cannot attract an inactive primitive if this primitive is active.
The residual term therefore pulls the nearest inactive primitive toward every input point, weighted by how poorly the active primitives cover the point,
\begin{equation}
\mathcal{L}_{\mathrm{res}}=\frac{\sum_{i=1}^{N}w_i\min_{p_m\in\hat{\mathcal{P}}}|d_m(\mathbf{x}_i)|}{\sum_{i=1}^{N}w_i} ,
\label{eq:res}
\end{equation}
where the weight $w_i=\mathrm{sg}\big(\min_{p_m\in\bar{\mathcal{P}}}|d_m(\mathbf{x}_i)|\big)$ is the distance from $\mathbf{x}_i$ to the nearest active primitive, \ie, the per-point term of the coverage error $E(\bar{\mathcal{P}})$ in Eq.~\eqref{eq:error}.

The residual term guides the inactive primitives to poorly covered regions without supervising the volume, while the complementary term fits them to the missing surface and volume and penalizes extension beyond the object.
The network is trained from scratch in a single stage with \looseness=-1
\begin{equation}
\mathcal{L}=\underbrace{\mathcal{L}_{\mathrm{rec}}(\bar{\mathcal{P}})}_{\text{active primitives}}+\underbrace{\mathcal{L}_{\mathrm{comp}}+\mathcal{L}_{\mathrm{res}}}_{\text{inactive primitives (RCL)}}.
\label{eq:total}
\end{equation}
Once an inactive primitive covers a missing region, its coverage contribution can exceed $\tau$, in which case it is reactivated and recovers the region (Fig.~\ref{fig:fig1}(b)).
At inference, one forward pass followed by coverage-driven activation yields the active primitives $\bar{\mathcal{P}}$ as the final decomposition, and $\tau$ can be changed without retraining.

%% file: table/Shapenet.tex
\begin{table*}[t!]
\setlength{\tabcolsep}{7pt}
\centering
\small
\caption{\textbf{Quantitative results on ShapeNet.}
In-category results use all 13 categories, and out-of-category results use the 7 categories unseen during training.
$L_1$ and $L_2$ are multiplied by $10^2$, \#Prim. is the average number of primitives, and Runtime is measured per shape. Bold marks the best result in each group. $\dagger$ and $\ddagger$ indicate results reported by SuperFlex~\cite{superflex} and SuperDec~\cite{superdec}, respectively.}
\label{tab:shapenet}
\vspace{-0.2cm}
\begin{tabular}{l|ccccc|ccccc|c}
    \toprule
    \multirow{2}{*}{Model}
    & \multicolumn{5}{c|}{In-category}
    & \multicolumn{5}{c|}{Out-of-category}
    & \multirow{2}{*}{\shortstack{Runtime\\(s) $\downarrow$}} \\
    & IoU$\uparrow$ & F$\uparrow$ & $L_1$$\downarrow$ & $L_2$$\downarrow$ & \#Prim.
    & IoU$\uparrow$ & F$\uparrow$ & $L_1$$\downarrow$ & $L_2$$\downarrow$ & \#Prim. & \\
    \midrule
    \rowcolor{black!6}
    \multicolumn{12}{l}{\textit{Feed-forward}} \\
    SQ$^{\dagger,\ddagger}$
    & 0.27 & 0.13 & 3.67 & 0.29 & 10
    & -- & -- & 4.19 & 0.354 & 9 & 0.0065 \\
    CSA$^{\dagger,\ddagger}$
    & 0.42 & 0.14 & 3.52 & 0.30 & 7.85
    & -- & -- & 4.90 & 0.427 & 11.75 & \textbf{0.0040} \\
    SuperDec
    & 0.59 & 0.2843 & 1.77 & 0.050 & 5.80
    & 0.62 & 0.1993 & 2.17 & 0.080 & 5.09 & 0.0105 \\
    SuperFlex
    & 0.72 & 0.3706 & 1.55 & 0.044 & 5.64
    & 0.70 & 0.2116 & 2.10 & 0.075 & 4.69 & 0.0109 \\
    \rowcolor{red!12}
    Ours
    & \textbf{0.85} & \textbf{0.4992} & \textbf{1.29} & \textbf{0.032} & 4.89
    & \textbf{0.84} & \textbf{0.3936} & \textbf{1.49} & \textbf{0.039} & 3.96 & 0.0567 \\
    \midrule
    \rowcolor{black!6}
    \multicolumn{12}{l}{\textit{Per-shape optimization}} \\
    EMS
    & 0.47 & 0.3084 & 2.86 & 0.287 & 6.67
    & 0.67 & 0.3044 & 2.15 & 0.119 & 6.05 & 7.82 \\
    Marching-Primitives
    & 0.83 & 0.4376 & 1.65 & 0.092 & 30.75
    & 0.89 & 0.3596 & 1.81 & 0.078 & 39.64 & 163 \\
    SuperDec + LM
    & 0.62 & 0.3209 & 1.70 & 0.047 & 5.80
    & 0.66 & 0.2535 & 2.00 & 0.071 & 5.09 & \textbf{0.314} \\
    SuperFlex + TTO
& 0.87 & 0.49 & 1.32 & 0.036 & 5.64
& 0.87 & 0.4016 & 1.62 & 0.055 & 4.69 & 14.5 \\
    \rowcolor{red!12}
    Ours + TTO
    & \textbf{0.90} & \textbf{0.5025} & \textbf{1.29} & \textbf{0.033} & 4.89
    & \textbf{0.91} & \textbf{0.4321} & \textbf{1.45} & \textbf{0.040} & 3.96 & 14.5 \\
    \bottomrule
\end{tabular}
\vspace{-0.2cm}
\end{table*}

%% file: sec/4_Experiments.tex
\section{Experiments}
\noindent\textbf{Datasets.}
For object-level decomposition, we evaluate on ShapeNet~\cite{shapenet}, a primitive decomposition benchmark~\cite{sq,superdec,superflex}, using the standard 13 categories and train/test split~\cite{r2n2}.
In the out-of-category setting~\cite{superdec}, we train on 6 categories and evaluate on the 7 unseen ones.
For scene-level generalization, we use 2,661 objects from 50 ScanNet++ validation scenes~\cite{scannetpp} and 2,262 objects from 18 Replica scenes~\cite{replica}.
We extract objects using ground-truth instance masks and apply the ShapeNet-trained model without retraining.

\noindent\textbf{Baselines.}
We compare with feed-forward methods, which predict primitives in a single forward pass (SQ~\cite{sq}, CSA~\cite{csa}, SuperDec~\cite{superdec}, and SuperFlex~\cite{superflex}), and per-shape optimization methods, which iteratively optimize each test shape (EMS~\cite{ems}, Marching-Primitives~\cite{marching}, SuperDec with Levenberg--Marquardt (LM) refinement, and SuperFlex with Test-Time Optimization (TTO)).

\noindent\textbf{Metrics.}
For point-cloud-based methods, we use 4,096 points sampled by FPS as input~\cite{superdec,superflex}.
Chamfer distances ($L_1$, $L_2$) and F-score are computed between the input points and 4,096 points sampled from the primitive meshes~\cite{superdec}.
IoU between the union of the primitives and the object is computed at 100k query points, each labeled as inside or outside the object.
Since these labels are unavailable for scene objects, we instead report normal consistency (NC) between the surface normals of the reconstructed primitives and the ground-truth object surfaces.
\#Prim.\ counts the active primitives for our method and those with an existence probability above 0.5 for the baselines, and is not ranked since the number of primitives needed to cover an object depends on its geometry.

\input{figure/3_figure}
\noindent\textbf{Implementation Details.}
We use $M=16$ superquadric tokens, matching the number of primitives predicted by SuperDec and SuperFlex~\cite{superdec,superflex}, and take the first 16 points of the FPS-ordered input as the anchors.
The encoder and decoder adopt the architectures of Point-MAE~\cite{pointmae} and DETR~\cite{detr}, respectively.
Each shape uses 2,048 query points inside and 2,048 outside the object, and the distance is refined with 4 Gauss--Newton steps, as detailed in Sec.~\ref{sec:supp_distance} of the supplementary material.
The network is trained from scratch in a single stage for 1,000 epochs with a batch size of 128 on four RTX 3090 GPUs, using AdamW with a learning rate of $2\times10^{-4}$ and a weight decay of 0.01.
We set $\tau=0.005$ (0.5\% of the object size) in all experiments. \looseness=-1
\input{table/ScanNet++_Replica}
\subsection{Comparison with State-of-the-Art Methods}
\label{subsec:sota}

\noindent\textbf{Object-level decomposition.}
On ShapeNet (Tab.~\ref{tab:shapenet}), our method outperforms the prior feed-forward methods in every reconstruction metric while using fewer primitives, since coverage-driven activation deactivates only the primitives whose regions remain covered and RCL recovers the missing regions.
The same holds in the out-of-category setting, as the activation is computed from the input points and the predicted geometry rather than from a learned existence probability, allowing it to apply to unseen categories without modification.
Compared with the prior per-shape optimization methods, our method achieves lower Chamfer distances than all of them and an IoU comparable to SuperFlex with TTO.
Our method is slower than the other feed-forward methods, since coverage-driven activation computes the point-to-primitive distances after the forward pass, but still takes only tens of milliseconds per shape and remains more than $200\times$ faster than SuperFlex with TTO, which also requires the ground-truth occupancy of each test shape.
With the same TTO under a matched runtime (Ours + TTO), our method outperforms all per-shape optimization methods in every reconstruction metric, since the optimization starts from a more accurate feed-forward prediction.\looseness=-1

\noindent\textbf{Scene-level generalization.}
On the scene objects (Tab.~\ref{tab:scene}), our method outperforms the prior methods in every reconstruction metric, which shows that the learned geometry and the activation generalize to real-world objects.
The higher normal consistency further indicates that the primitive surfaces follow the orientation of the object surfaces rather than only lying close to the surfaces.
Since the sparsity regularization lowers the number of primitives without considering the coverage, SuperDec uses slightly fewer primitives than our method at the cost of a far larger error.
In contrast, the number of primitives of our method is determined by the coverage of each object rather than by a sparsity regularization, so our method keeps the primitives for object parts active while still using fewer primitives than SuperFlex.

\input{figure/6_figure}
\input{table/Ablation}
\subsection{Qualitative Comparison}
\label{subsec:qualitative}
\noindent\textbf{Object-level decomposition.}
In Fig.~\ref{fig:qualitative_results}, the prior feed-forward methods~\cite{superdec,superflex} show the two failure cases illustrated in Fig.~\ref{fig:fig1}(a).
First, object parts remain uncovered, such as the airplane's jet engines (2nd column), the dividers of the bench (4th column), and the mast of the boat (6th column).
Second, neighbor distortion appears, such as the fuselage primitive extending over the airplane wings (1st column) and the single primitive that covers both the front wing and the front body of the car (3rd column).
In contrast, our method preserves the part structure of the objects. \looseness=-1

\noindent\textbf{Scene-level generalization.}
On the Replica scenes in Fig.~\ref{fig:scene_qualitative}, the prior methods lose thin structures such as the bicycle frame (top row) and represent the beds and pillows with primitives that deviate from the object surfaces (bottom row).
Since the existence probability is supervised by the number of assigned points, primitives representing parts with few points tend to be removed.
In contrast, coverage-driven activation keeps these primitives active, since the parts would otherwise be left uncovered.

\subsection{Ablation Study}
\label{subsec:ablation}
Tab.~\ref{tab:ablation} analyzes the components of our method on ShapeNet, with all models trained under the same settings.
Keeping all 16 primitives active (first row) fills the object volume best, but several primitives cover the same part, so the decomposition is not compact and does not provide an interpretable part-level representation.
Applying coverage-driven activation to this model only at inference (second row) deactivates more than half of the primitives, but the active primitives alone leave regions uncovered and the reconstruction degrades, so compactness must be learned during training.
When the activation is also applied in training and the loss is computed on the active primitives (third row), the number of primitives decreases further and every metric improves.
Adding RCL (fourth row) further improves every metric with slightly more active primitives, since the inactive primitives learn the regions that the active primitives miss and are reactivated. The number of primitives alone thus does not determine the reconstruction accuracy.
The gap to the first row in filling the object volume is the cost of compactness, which the threshold $\tau$ controls (Sec.~\ref{sec:supp_tau}).

\input{figure/4_figure}
\input{figure/5_figure}
\subsection{Analysis}
\label{subsec:analysis}
\noindent\textbf{Initialization with FPS anchors.}
Fig.~\ref{fig:fig4}(a) compares the coverage error $E$ (Eq.~\eqref{eq:error}) of the active primitives for our model with and without the FPS anchors under the same settings.
Without the anchors, the translation of each primitive is predicted from a superquadric token as in SuperDec~\cite{superdec}, so the initial translations depend on the randomly initialized network rather than on the object, and the coverage error starts higher, decreases more slowly, and fluctuates.
With the anchors, the primitives start on the object surface and spread over the object, so the coverage error is lower from the start and decreases steadily, showing that the anchors provide a good initialization for training from scratch.

\noindent\textbf{Effect of sparsity regularization.}
Fig.~\ref{fig:fig4}(b) compares the number of primitives and the coverage error of SuperDec~\cite{superdec} and our method during training.
SuperDec follows a training schedule that raises the weight of the sparsity regularization midway through training so that fewer primitives are kept.
Right after this increase, the coverage error rises sharply, since the sparsity regularization also removes primitives that cover object parts.
The coverage error does not return to the previous level until the end of training, and SuperFlex~\cite{superflex}, which is initialized from such a SuperDec model, inherits the removed primitives.
In contrast, our method needs no such schedule, and after early training, the number of active primitives stays nearly constant while the coverage error keeps decreasing.\looseness=-1

\noindent\textbf{Geometric supervision of removed and inactive primitives.}
Fig.~\ref{fig:fig5} compares the gradient that the training loss gives to the geometry of each primitive, normalized by the median gradient of the primitives that remain in the decomposition.
In SuperDec~\cite{superdec} and SuperFlex~\cite{superflex}, most removed primitives receive less than 1\% of this median, so their geometry is effectively no longer updated, which is consistent with the coverage error that does not recover in Fig.~\ref{fig:fig4}(b).
In contrast, the inactive primitives of our method receive gradients on a scale comparable to that of the active primitives, because RCL trains them on the regions that the active primitives leave uncovered, so the inactive primitives keep refining their geometry and can be reactivated.
\input{figure/7_figure}

\subsection{Application to Manipulation}
\label{subsec:manipulation}
We examine whether the decomposition preserves the local geometry that downstream manipulation requires~\cite{approximate_covex_decompose}.
For each method, we plan the tool motion on the predicted primitives and execute the motion on the same ground-truth object in MuJoCo~\cite{mujoco}, with the same planning rule, controller, and physical parameters (Fig.~\ref{fig:fig7}).
With the gripper, SuperDec fails to grasp the bench and SuperFlex grasps the bench but fails to lift the bench, whereas the motion planned on our primitives succeeds in both.
With the hook, the mug can be lifted only when the hook passes through the handle and forms a supporting contact, which requires both the opening inside the handle and the surface that supports the mug.
SuperDec and SuperFlex do not preserve this opening, so the planned motion fails on the ground-truth mug.
In contrast, our method keeps the primitives of the handle active and preserves the opening, so the hook passes through the handle and lifts the mug.
These results show that covering each object part with its own primitive preserves the local geometry on which manipulation relies.
A motion planned on a few primitives from a single forward pass succeeds on the ground-truth object, which makes the decomposition directly usable as a planning representation.

%% file: figure/3_figure.tex
\begin{figure*}[t]
    \centering
    \includegraphics[width=\textwidth]{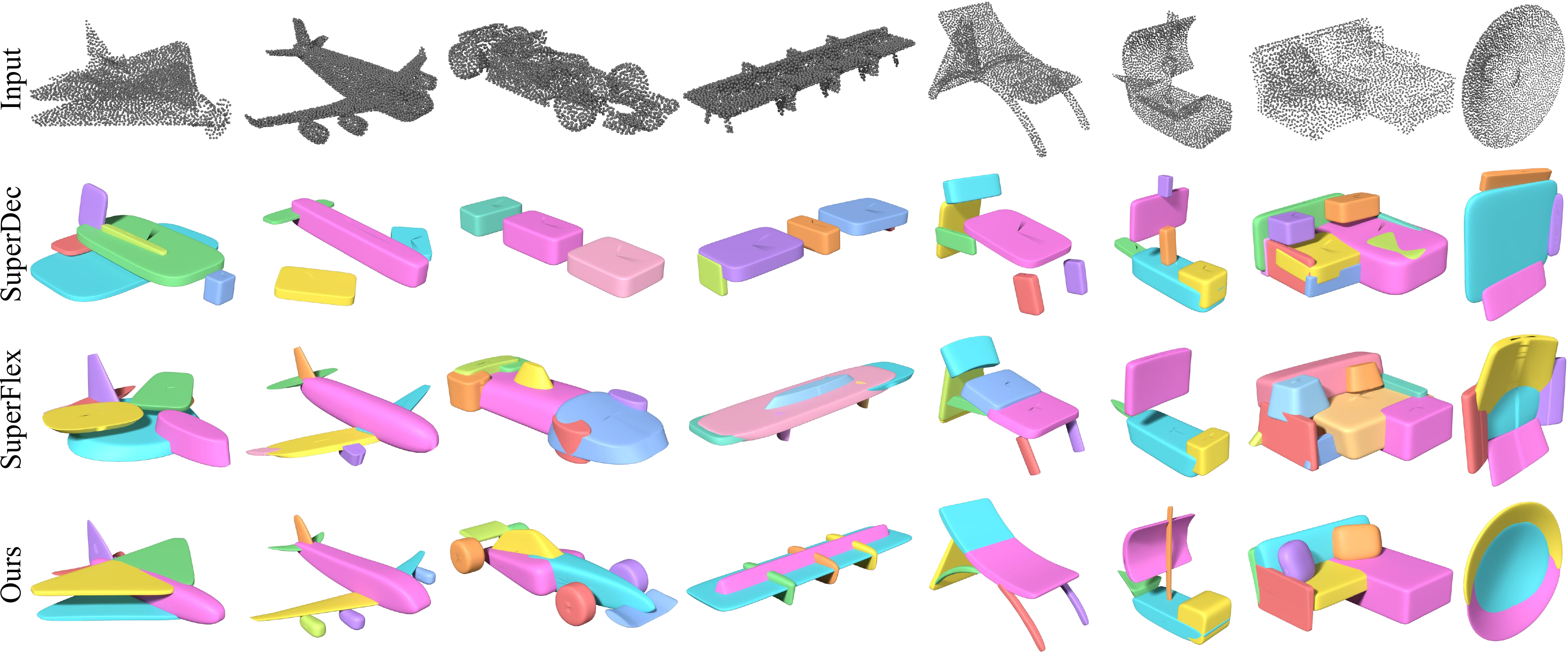}
    \vspace{-0.5cm}
    \caption{\textbf{Qualitative comparison on ShapeNet.}
Prior methods leave parts uncovered (2nd, 4th, and 6th columns) or let a neighboring primitive extend over a removed part (1st and 3rd columns). Our method keeps a separate primitive active for each part.}
\vspace{-0.2cm}
    \label{fig:qualitative_results}
\end{figure*}

%% file: table/ScanNet++_Replica.tex
\begin{table}[t]
\setlength{\tabcolsep}{5.5pt} %
\centering
\small
\caption{\textbf{Quantitative results on objects from 3D scenes.}
The model trained on ShapeNet is applied without retraining to objects extracted with ground-truth instance masks from ScanNet++ and Replica.
L1 and L2 are scaled as in \cref{tab:shapenet}.}
\vspace{-0.25cm}
\label{tab:scene}
\begin{tabular}{l|ccccc}
    \toprule
    Model & $L_1$$\downarrow$ & $L_2$$\downarrow$ & F$\uparrow$ & NC$\uparrow$ & \#Prim. \\
    \midrule \rowcolor{black!6}
    \textit{ScanNet++} & & & & & \\
    SuperDec      & 2.30 & 0.107 & 0.2666 & 0.731 & 4.67 \\
    SuperDec + LM & 2.21 & 0.103 & 0.3299 & 0.736 & 4.67 \\
    SuperFlex     & 1.68 & 0.061 & 0.3747 & 0.778 & 6.08 \\
    \rowcolor{red!10}
    Ours          & \textbf{1.26} & \textbf{0.030} & \textbf{0.5302} & \textbf{0.853} & 4.98 \\
    \midrule \rowcolor{black!6}
    \textit{Replica} & & & & & \\
    SuperDec      & 2.35 & 0.110 & 0.2649 & 0.782 & 4.18 \\
    SuperDec + LM & 2.28 & 0.108 & 0.3116 & 0.783 & 4.18 \\
    SuperFlex     & 1.84 & 0.073 & 0.3455 & 0.813 & 5.54 \\
    \rowcolor{red!10}
    Ours          & \textbf{1.39} & \textbf{0.039} & \textbf{0.4793} & \textbf{0.885} & 4.62 \\
    \bottomrule
\end{tabular}
\vspace{-0.25cm}
\end{table}

%% file: figure/6_figure.tex
\begin{figure*}[t]
    \centering
    \includegraphics[width=\textwidth]{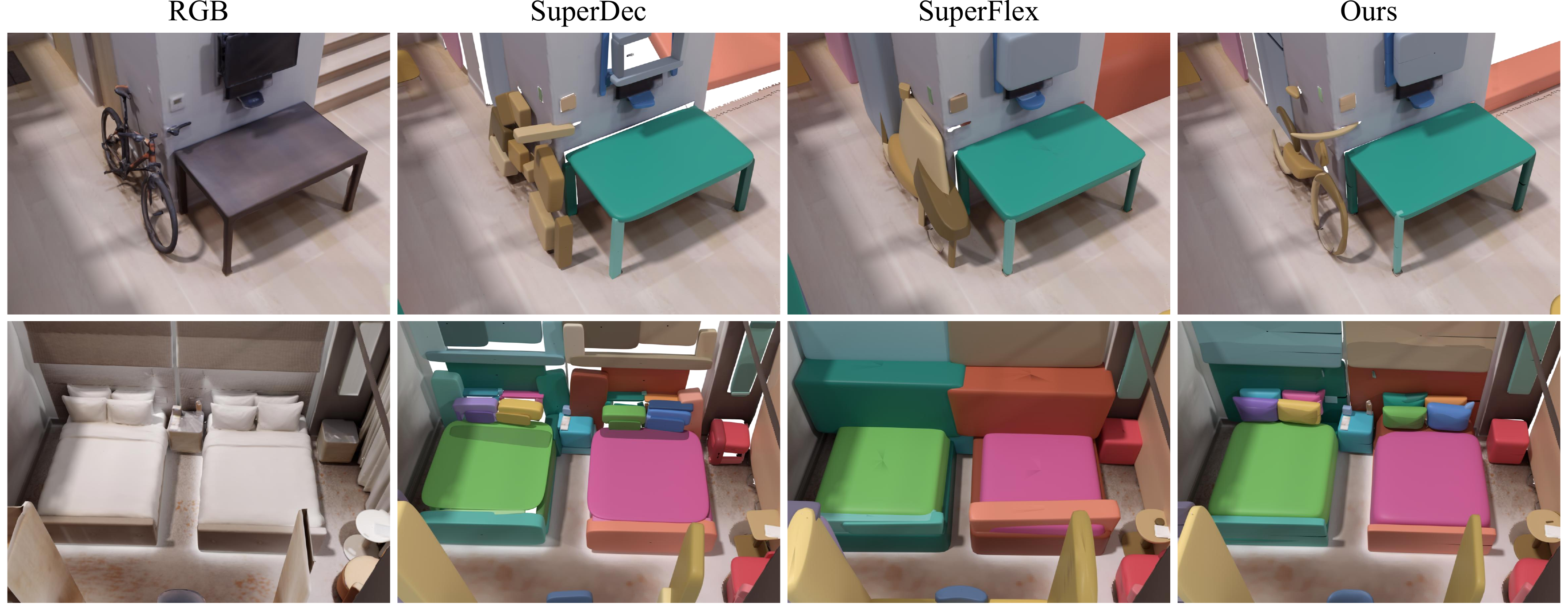}
    \vspace{-0.6cm}
    \caption{\textbf{Qualitative comparison on Replica scenes.}
Each object is decomposed by the model trained on ShapeNet without retraining.}
\label{fig:scene_qualitative}
\vspace{-0.3cm}
\end{figure*}

%% file: table/Ablation.tex
\begin{table}[t]
\centering
\caption{\textbf{Ablation of our components on ShapeNet.}
\emph{All active} uses all primitives and serves as a reference without compactness.}
\label{tab:ablation}
\small
\setlength{\tabcolsep}{3pt}
\renewcommand{\arraystretch}{1.1}
\begin{tabular}{l ccccc}
\toprule
Configuration & IoU$\uparrow$ & F$\uparrow$ & $L_1$$\downarrow$ & $L_2$$\downarrow$ & \#Prim. \\
\midrule
\textcolor{gray}{All active} & \textcolor{gray}{0.909} & \textcolor{gray}{0.474} & \textcolor{gray}{1.376} & \textcolor{gray}{0.0388} & \textcolor{gray}{16.00} \\
\midrule
Activation at inference & 0.819 & 0.476 & 1.422 & 0.0430 & 7.11 \\
+ Activation in training & 0.834 & 0.493 & 1.314 & 0.0340 & 4.50 \\
\rowcolor{gray!15}
+ RCL (Ours) & \textbf{0.845} & \textbf{0.499} & \textbf{1.291} & \textbf{0.0321} & 4.89 \\
\bottomrule
\end{tabular}
\vspace{-0.25cm}
\end{table}

%% file: figure/4_figure.tex
\begin{figure}[t]
    \centering
    \includegraphics[width=\linewidth]{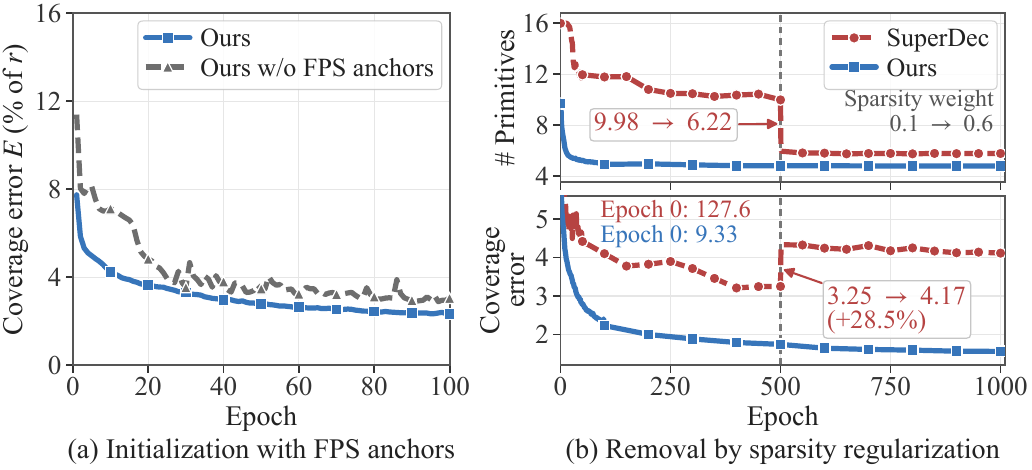}
    \vspace{-0.5cm}
    \caption{\textbf{Training dynamics.}
(a) Coverage error $E$ with and without FPS anchors during early training.
(b) Number of primitives and $E$ of SuperDec~\cite{superdec} and our method over the whole training, where SuperDec increases the sparsity weight during training.}
\vspace{-0.4cm}
\label{fig:fig4}
\end{figure}

%% file: figure/5_figure.tex
\begin{figure}[t]
    \centering
    \includegraphics[width=\linewidth]{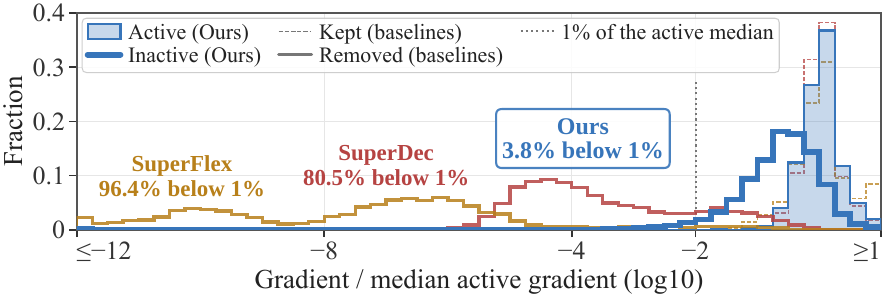}
    \vspace{-0.6cm}
    \caption{\textbf{Geometric gradient of removed and inactive primitives.}
Gradients of the primitives removed by SuperDec and SuperFlex and of the inactive primitives of our method are normalized by the median over the kept or active primitives of each method, and the dotted line marks 1\% of this median.}
    \label{fig:fig5}
    \vspace{-0.4cm}
\end{figure}

%% file: figure/7_figure.tex
\begin{figure}[t]
    \centering
    \includegraphics[width=\linewidth]{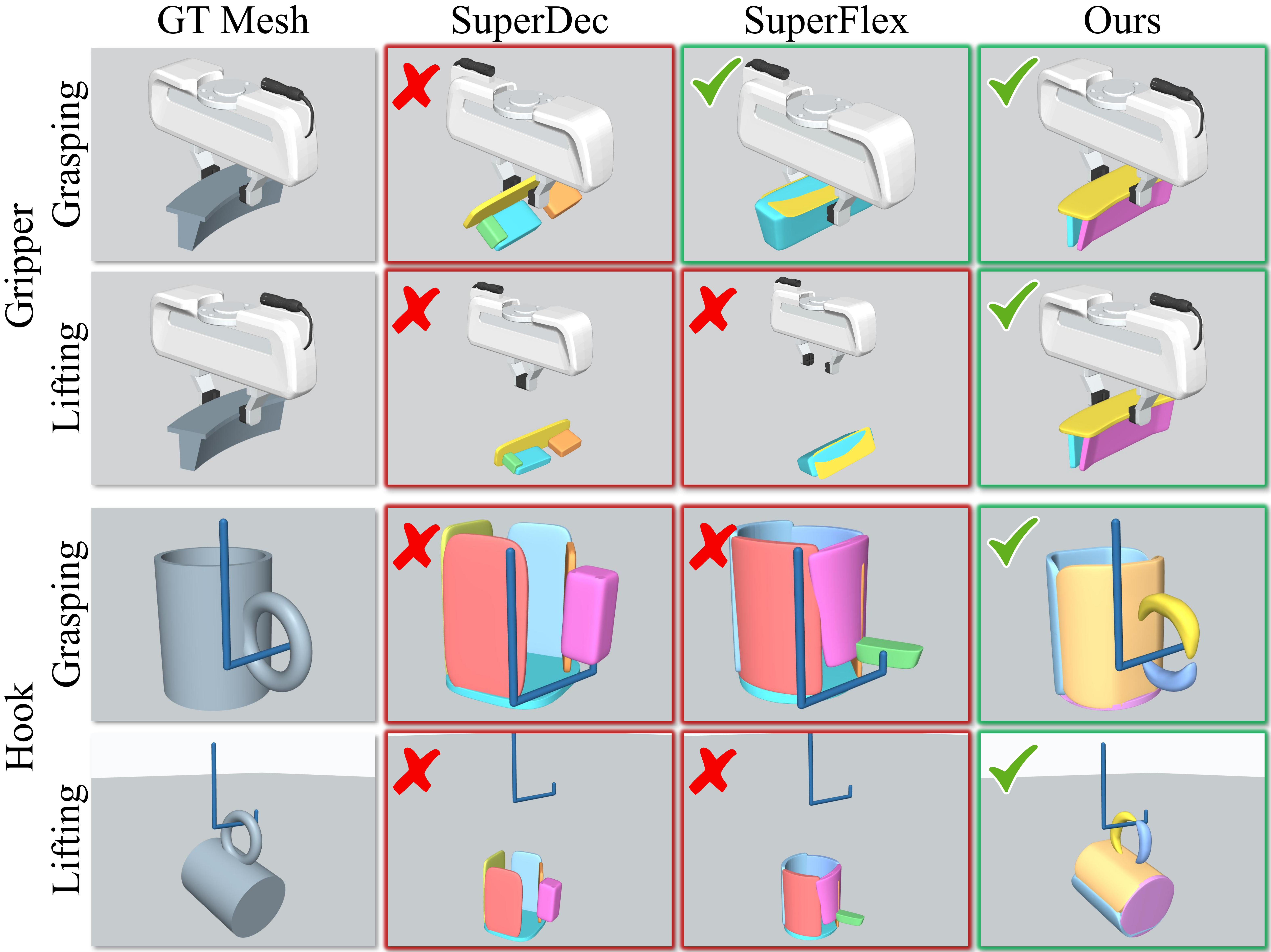}
    \vspace{-0.6cm}
    \caption{\textbf{Manipulation planned on the predicted primitives.}
Grasping and lifting with a gripper and a hook.}
    \label{fig:fig7}
    \vspace{-0.4cm}
\end{figure}

%% file: sec/5_conclusion.tex
\section{Conclusion}
We presented CoverSQ, a feed-forward superquadric decomposition framework that derives compactness from coverage.
Coverage-driven activation deactivates a primitive only when the other primitives still cover its region, and RCL keeps training the inactive primitives on the regions that the active primitives leave uncovered so that they can be reactivated.
Since compactness follows from the coverage, the training objective needs no sparsity regularization and no weight between reconstruction and sparsity, and a single threshold controls the compactness even after training.
Our framework performs comparably to prior methods with per-shape optimization without requiring such optimization at inference.
Our framework also generalizes to out-of-category objects and real-world scenes, and its primitives support manipulation planning in simulation.

%% file: sec/X_suppl.tex
\clearpage
\maketitlesupplementary
\appendix

\section{Implementation Details}
\label{sec:supp_impl}

\subsection{Network Architecture}
\label{subsec:supp_network}
The point-patch encoder~\cite{pointmae} groups the input points into 256 local patches of 32 points and processes the patch tokens with 12 transformer blocks of 6 attention heads.
The decoder~\cite{detr} updates the superquadric tokens with 6 transformer blocks of 6 attention heads.
The geometry head is a two-layer MLP with a GELU activation, and its output is converted into the parameters $\Theta_m$ as described in Sec.~\ref{subsec:supp_param}.

\subsection{Primitive Parameterization}
\label{subsec:supp_param}
Tab.~\ref{tab:supp_param} lists how the 26 output values of the geometry head are converted into the parameters $\Theta_m$ within their valid ranges.
A primitive is tapered and bent along its $z$-, $x$-, and $y$-axes in this order.
For each axis, both deformations have one component for each of the two directions perpendicular to the axis.
Tapering along an axis makes the primitive linearly narrower toward one end.
Bending an axis curves the primitive along a circular arc with the curvature $\kappa$, which is the inverse of the radius of the arc.
The two components of the bending form a curvature vector $\mathbf{b}$, whose direction gives the bending direction and whose norm gives the curvature as
\begin{equation}
\kappa=\tanh\!\big(\|\mathbf{b}\|_2\big)\,\min\!\Big(\frac{1}{h},\frac{\pi}{\ell}\Big),
\label{eq:supp_curvature}
\end{equation}
where $h$ and $\ell$ are the half-sizes of the primitive along the bending direction and along the bent axis, respectively.
Since $\tanh(\cdot)<1$, the radius $1/\kappa$ stays larger than $h$, so the inner side of the primitive does not fold over, and the bent axis spans an angle $2\kappa\ell$ below $2\pi$, so the primitive does not close into a ring.
Unlike a prior method~\cite{superflex}, which tapers only along the $z$-axis and predicts the curvature and the angle of each bending separately, we taper along all three axes and represent each bending by a single curvature vector.

The dimensions of the shape, pose, and deformation in Fig.~\ref{fig:fig2} of the main paper are the degrees of freedom in Tab.~\ref{tab:supp_param}, so the rotation counts as three although the geometry head outputs six values for it.

\begin{table}[t]
\centering
\small
\caption{\textbf{Output of the geometry head.}
Outputs and DoF are the numbers of output values and degrees of freedom.}
\label{tab:supp_param}
\setlength{\tabcolsep}{4pt}
\begin{tabular}{l cc l}
\toprule
Parameter & Outputs & DoF & Conversion \\
\midrule
Scales $\mathbf{s}_m$ & 3 & 3 & sigmoid, $(0,1)$ \\
Exponents $\boldsymbol{\epsilon}_m$ & 2 & 2 & $0.1+1.8\,$sigmoid, $(0.1,1.9)$ \\
Rotation $\mathbf{R}_m$ & 6 & 3 & 6D, Gram--Schmidt~\cite{zhou2019continuity} \\
Offset $\boldsymbol{\delta}_m$ & 3 & 3 & -- \\
Tapering $\mathbf{k}_m$ & $3\times2$ & 6 & tanh, $(-1,1)$ \\
Bending $\boldsymbol{\beta}_m$ & $3\times2$ & 6 & Eq.~\eqref{eq:supp_curvature} \\
\midrule
Total & 26 & 23 & \\
\bottomrule
\end{tabular}
\vspace{-0.25cm}
\end{table}

\section{Point-to-Primitive Distance}
\label{sec:supp_distance}

\begin{table*}[t]
\centering
\small
\caption{\textbf{Error of the point-to-primitive distance.}
Errors are the absolute differences from the reference distance in \% of $r$, where $\tau$ corresponds to 0.5\%.
The reference starts from the closest of 65,536 surface samples and applies 16 Gauss–Newton steps.
Thin primitives have a ratio of the shortest to the longest axis below 0.2, and strongly deformed primitives have a largest tapering above 0.3 or a bending curvature times the axis length above 0.3.
The 282,530 pairs of an input point and an active primitive within $0.05r$ are collected from 64 evaluation shapes, and the percentages give the share of the pairs in each group.}
\label{tab:supp_distance}
\setlength{\tabcolsep}{8pt}
\begin{tabular}{l ccc cc cc}
\toprule
& \multicolumn{3}{c}{All pairs} & \multicolumn{2}{c}{Mean by thickness} & \multicolumn{2}{c}{Mean by deformation} \\
\cmidrule(lr){2-4}\cmidrule(lr){5-6}\cmidrule(lr){7-8}
Distance & Mean & Median & 90\% & Thin (86\%) & Thick (14\%) & Strong (27\%) & Weak (73\%) \\
\midrule
Radial~\cite{superflex} & 3.875 & 1.094 & 10.595 & 4.395 & 0.722 & 4.439 & 3.672 \\
w/o Gauss--Newton & 1.219 & 0.916 & 2.797 & 1.244 & 1.067 & 0.788 & 1.374 \\
Ours & \textbf{0.004} & \textbf{$<$0.001} & \textbf{$<$0.001} & \textbf{0.004} & \textbf{$<$0.001} & \textbf{0.002} & \textbf{0.004} \\
\bottomrule
\end{tabular}
\end{table*}

\begin{table*}[t]
\centering
\small
\caption{\textbf{Additional ablation on ShapeNet.}
The upper block shows SuperFlex initialized from a pretrained SuperDec model, as in its public release, and SuperFlex trained from scratch.
The lower block starts from a model trained from scratch with the FPS anchors, our Gauss--Newton (GN) distance instead of the radial distance of SuperFlex, and our network reduced to a size comparable to that of SuperFlex.
Selection is the existence head of SuperFlex or our coverage-driven activation (Act.) with RCL, whose contributions are given separately in Tab.~\ref{tab:ablation} of the main paper.
Loss and Network are those of SuperFlex (SF) or ours, with the number of network parameters in parentheses.
SuperFlex trained from scratch keeps no primitive on any test shape, so its surface metrics are undefined. $L_1$ and $L_2$ are multiplied by $10^2$, and \#Prim.\ is the average number of primitives.}
\label{tab:supp_ablation}
\setlength{\tabcolsep}{8pt}
\begin{tabular}{cccccc ccccc}
\toprule
\multicolumn{6}{c}{Components} & \multicolumn{5}{c}{ShapeNet (in-category)} \\
\cmidrule(lr){1-6}\cmidrule(lr){7-11}
Init. & FPS & Distance & Selection & Loss & Network & IoU$\uparrow$ & F$\uparrow$ & $L_1$$\downarrow$ & $L_2$$\downarrow$ & \#Prim. \\
\midrule
SuperDec & & Radial & Existence & SF & SF (2.0M) & 0.718 & 0.371 & 1.55 & 0.044 & 5.64 \\
\textbf{Scratch} & & Radial & Existence & SF & SF (2.0M) & 0.000 & -- & -- & -- & 0.00 \\
\midrule
Scratch & \checkmark & GN & Existence & SF & Ours (2.6M) & 0.764 & 0.430 & 1.58 & 0.069 & 4.12 \\
Scratch & \checkmark & GN & \textbf{Act.\,+\,RCL} & SF & Ours (2.6M) & 0.780 & 0.432 & 1.50 & 0.045 & 4.71 \\
Scratch & \checkmark & GN & Act.\,+\,RCL & \textbf{Ours} & Ours (2.6M) & 0.804 & 0.472 & 1.34 & 0.034 & 4.88 \\
Scratch & \checkmark & GN & Act.\,+\,RCL & Ours & \textbf{Ours (36.4M)} & \textbf{0.845} & \textbf{0.499} & \textbf{1.29} & \textbf{0.032} & 4.89 \\
\bottomrule
\end{tabular}
\end{table*}

\subsection{Gauss--Newton Refinement}
\label{subsec:supp_gn}
We parameterize the surface of a primitive $p_m$ by the latitude $\eta\in[-\pi/2,\pi/2]$ and the longitude $\omega\in[-\pi,\pi)$ of the superquadric~\cite{sq1981},
\begin{equation}
\mathbf{y}(\eta,\omega)=\mathbf{R}_m\,D_m\!\left(\begin{bmatrix}s_x\cos^{\epsilon_1}\!\eta\,\cos^{\epsilon_2}\!\omega\\ s_y\cos^{\epsilon_1}\!\eta\,\sin^{\epsilon_2}\!\omega\\ s_z\sin^{\epsilon_1}\!\eta\end{bmatrix}\right)+\mathbf{t}_m ,
\label{eq:supp_surface}
\end{equation}
where the powers keep the sign of their base and $D_m$ applies the tapering and the bending of $p_m$.
For a point $\mathbf{q}$, we sample 4,096 surface points of $p_m$ and take the surface coordinates $(\eta,\omega)$ of the sample closest to $\mathbf{q}$ as the initial estimate~\cite{superdec}.
We then minimize $\|\mathbf{q}-\mathbf{y}(\eta,\omega)\|_2^2$ with four Gauss--Newton steps~\cite{numerical_optimization},
\begin{equation}
(\eta,\omega)\leftarrow(\eta,\omega)+\big(\mathbf{J}^{\top}\mathbf{J}\big)^{-1}\mathbf{J}^{\top}\big(\mathbf{q}-\mathbf{y}(\eta,\omega)\big),
\label{eq:supp_gn}
\end{equation}
where $\mathbf{J}=\partial\mathbf{y}/\partial(\eta,\omega)\in\mathbb{R}^{3\times2}$ is the Jacobian of the surface point with respect to $(\eta,\omega)$.
The distance $\|\mathbf{q}-\mathbf{y}(\eta,\omega)\|_2$ at the refined coordinates, multiplied by the sign $\sigma_m(\mathbf{q})$ in Eq.~\eqref{eq:distance} of the main paper, gives $d_m(\mathbf{q})$.
Here, $\sigma_m(\mathbf{q})$ is the sign of $F-1$ at $\mathbf{q}$ mapped to the canonical space of $p_m$ by undoing its pose and deformation.
We use this distance in the training losses and in coverage-driven activation. \looseness=-1

\subsection{Accuracy of the Distance}
\label{subsec:supp_distance_error}
Coverage-driven activation deactivates a primitive whose coverage contribution is below $\tau=0.005$, which corresponds to 0.5\% of the object size $r$.
The point-to-primitive distance must therefore be accurate well below this level.
Otherwise, the approximation error of the distance, rather than the actual coverage, can decide whether a primitive is active. \looseness=-1

We compare three distances.
The radial distance of a prior method~\cite{superflex} measures the distance to the surface along the ray from the center of the primitive through the point, which generally does not reach the nearest surface point.
The distance without Gauss--Newton refinement is the distance to the closest surface sample, and our distance refines this sample as in Sec.~\ref{subsec:supp_gn}.
As the reference, we use the distance computed with a much finer sampling and more iterations.
We measure the error on the pairs of an input point and a nearby active primitive of the final model, since distant pairs barely affect the activation and the losses, and report it separately for thin and strongly deformed primitives.

Tab.~\ref{tab:supp_distance} shows that the mean error of the radial distance is 3.9\% of $r$, about eight times $\tau$~(0.5\%).
This error depends more on the thickness of the primitive than on its deformation.
For a point above a thin plate and far from its center, the nearest surface point lies right below the point, but the ray from the center leaves the plate near the center, so the radial distance is much longer than the actual distance.
For a thick primitive such as a sphere, the ray from the center reaches the nearest surface point, so the error remains small.
Since the radial distance overestimates the distance to a point outside the primitive, a thin primitive appears farther from the points that it actually covers, and its coverage contribution is underestimated.
Without Gauss--Newton refinement, the distance is overestimated by up to the spacing between the surface samples, so the error remains above $\tau$ in every group.
Our distance reduces the error far below $\tau$ in every group.
Since the reference is computed in the same manner, this result shows the agreement with a finer numerical reference rather than the error with respect to an exact solution. \looseness=-1

\section{Additional Ablation}
\label{sec:supp_ablation}
To examine the contribution of each component, we perform an additional ablation on ShapeNet that changes the components of SuperFlex~\cite{superflex} step by step toward our method (Tab.~\ref{tab:supp_ablation}), where Act.\ denotes coverage-driven activation.

SuperFlex is initialized from a pretrained SuperDec model in its public release.
When it is trained from scratch, the existence head removes all primitives, so no primitive remains on any test shape.
The existence-based removal of SuperFlex thus depends on this initialization.
With the FPS anchors, the Gauss--Newton distance, and our network reduced to a size comparable to that of SuperFlex, a model trained from scratch achieves a higher IoU and F-score than SuperFlex initialized from SuperDec.
Its $L_2$ is still large, however, since the existence head keeps few primitives and $L_2$ grows with the large errors at the parts that these primitives do not cover.

Replacing the existence head with Act.\ and RCL keeps the primitives needed to cover the object, which markedly reduces $L_2$ with slightly more primitives and also improves the other metrics.
Our surface--volume reconstruction loss and our full network further improve every metric.
Since the rows up to our loss use the reduced network, the improvements from the FPS anchors, the distance, Act.\ and RCL, and the loss do not come from a larger network.

\section{Analysis of the Threshold $\tau$}
\label{sec:supp_tau}

\begin{table}[t]
\centering
\small
\caption{\textbf{Effect of the threshold $\tau$ on ShapeNet.}
The final model is evaluated with different $\tau$ without retraining.
The highlighted row is the setting of the main paper.}
\label{tab:supp_tau_shapenet}
\setlength{\tabcolsep}{8pt}
\begin{tabular}{l ccccc}
\toprule
$\tau$ & IoU$\uparrow$ & F$\uparrow$ & $L_1$$\downarrow$ & $L_2$$\downarrow$ & \#Prim. \\
\midrule
0.00125 & 0.870 & 0.4959 & 1.26 & 0.029 & 6.96 \\
0.002   & 0.863 & 0.4984 & 1.26 & 0.029 & 6.12 \\
0.0025  & 0.860 & 0.4989 & 1.27 & 0.030 & 5.78 \\
0.003   & 0.856 & 0.4990 & 1.27 & 0.030 & 5.52 \\
\rowcolor{gray!15}
0.005   & 0.845 & 0.4992 & 1.29 & 0.032 & 4.89 \\
0.007   & 0.836 & 0.4984 & 1.32 & 0.035 & 4.48 \\
0.01    & 0.822 & 0.4966 & 1.37 & 0.042 & 4.03 \\
\bottomrule
\end{tabular}
\vspace{-0.25cm}
\end{table}

\begin{figure}[t]
\centering
\includegraphics[width=\columnwidth]{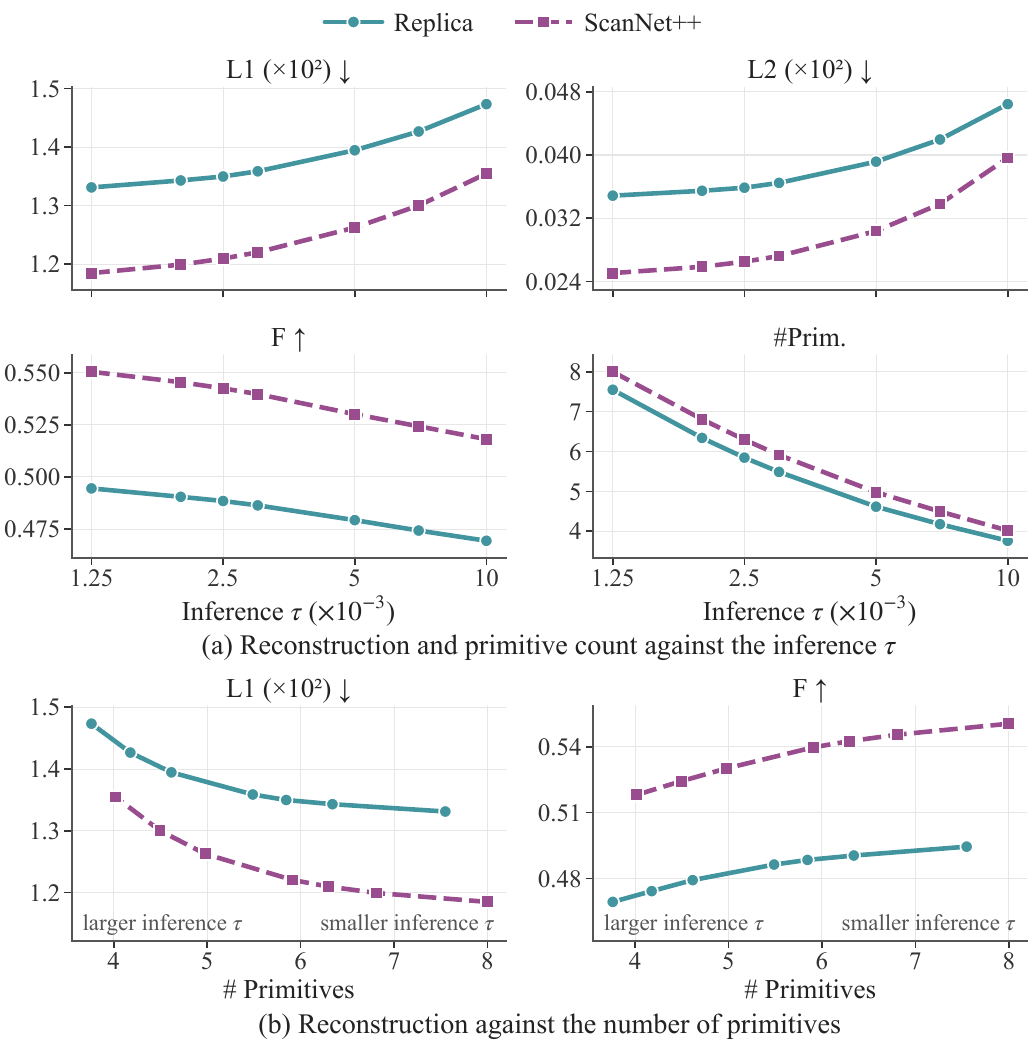}
\caption{\textbf{Effect of the threshold $\tau$ on the scene objects.}
The model trained on ShapeNet is evaluated on Replica and ScanNet++ with different $\tau$ without retraining, where $\tau=5\times10^{-3}$ is the setting of the main paper.}
\label{fig:supp_tau_scene}
\end{figure}

The threshold $\tau$ is the only hyperparameter that controls the compactness of our decomposition.
Since an active primitive must have a coverage contribution of at least $\tau$, a smaller $\tau$ also keeps the primitives with small contributions active, whereas a larger $\tau$ keeps only the primitives with large contributions.
We evaluate the final model, which is trained with $\tau=0.005$, while changing $\tau$ only at inference (Tab.~\ref{tab:supp_tau_shapenet} and Fig.~\ref{fig:supp_tau_scene}).

On all datasets, a smaller $\tau$ covers the object more closely with more primitives, and a larger $\tau$ yields a more compact decomposition, while the reconstruction changes smoothly (Fig.~\ref{fig:supp_tau_scene}(a)).
A single threshold thus controls the balance between compactness and accuracy, also on the scene objects, without retraining.
On ShapeNet, the F-score remains nearly constant over $\tau$, and the change of $\tau$ appears mainly in IoU and the Chamfer distances.

The threshold $\tau=0.005$ used in the main paper provides a good balance between compactness and accuracy.
On ShapeNet, increasing $\tau$ from 0.00125 to 0.005 reduces the number of primitives by about two while changing $L_2$ by only 0.003, whereas increasing $\tau$ further to 0.01 reduces it by less than one while changing $L_2$ by 0.010.
The scene objects show the same behavior (Fig.~\ref{fig:supp_tau_scene}(b)).

\section{Partial Observations}
\label{sec:supp_partial}

\begin{table}[t]
\centering
\small
\caption{\textbf{Partial observations of ABO objects.}
$L_1$ and $L_2$ are computed in meters, and F uses a threshold of 1\,cm.
Occ.\ and ASE mark training with occluded inputs and fine-tuning on ASE objects, respectively.
SuperFlex (robust) is trained with pseudo-label supervision.}
\label{tab:supp_abo}
\setlength{\tabcolsep}{2.4pt}
\begin{tabular}{l cc ccccc}
\toprule
Method & Occ. & ASE & IoU$\uparrow$ & F$\uparrow$ & $L_1$$\downarrow$ & $L_2$$\downarrow$ & \#Prim. \\
\midrule
SuperDec           & $\times$ & $\times$ & 0.227 & 0.131 & 5.36 & 0.89 & 6.98 \\
SuperFlex          & $\times$ & $\times$ & 0.193 & 0.161 & 5.44 & 1.08 & 7.76 \\
Ours               & $\times$ & $\times$ & 0.191 & 0.217 & 5.25 & 1.05 & 6.18 \\
\midrule
SuperFlex (robust) & \checkmark & \checkmark & 0.467 & 0.145 & 3.80 & 0.35 & 5.53 \\
Ours (robust)      & \checkmark & $\times$ & \textbf{0.594} & \textbf{0.274} & \textbf{2.72} & \textbf{0.22} & 4.63 \\
\bottomrule
\end{tabular}
\vspace{-0.25cm}
\end{table}

\begin{table}[t]
\centering
\small
\caption{\textbf{Results on the occluded ShapeNet test set.}
The inputs are occluded by the code of SuperFlex~\cite{superflex}, and the metrics are computed against the complete shapes.}
\label{tab:supp_occluded}
\setlength{\tabcolsep}{4pt}
\begin{tabular}{l ccccc}
\toprule
Method & IoU$\uparrow$ & F$\uparrow$ & $L_1$$\downarrow$ & $L_2$$\downarrow$ & \#Prim. \\
\midrule
SuperFlex (robust) & 0.390 & 0.180 & 3.26 & 0.30 & 5.07 \\
Ours (robust)      & \textbf{0.693} & \textbf{0.428} & \textbf{2.03} & \textbf{0.21} & 4.14 \\
\bottomrule
\end{tabular}
\vspace{-0.25cm}
\end{table}

\begin{table*}[t]
\centering
\small
\caption{\textbf{Per-category results on ShapeNet.}
$n$ is the number of test shapes, and bold marks the best result in each category.}
\label{tab:supp_category}
\setlength{\tabcolsep}{6.5pt}
\begin{tabular}{l r cccc cccc cccc}
\toprule
& & \multicolumn{4}{c}{SuperDec~\cite{superdec}} & \multicolumn{4}{c}{SuperFlex~\cite{superflex}} & \multicolumn{4}{c}{Ours} \\
\cmidrule(lr){3-6}\cmidrule(lr){7-10}\cmidrule(lr){11-14}
Category & $n$ & IoU$\uparrow$ & F$\uparrow$ & $L_1$$\downarrow$ & \#Prim. & IoU$\uparrow$ & F$\uparrow$ & $L_1$$\downarrow$ & \#Prim. & IoU$\uparrow$ & F$\uparrow$ & $L_1$$\downarrow$ & \#Prim. \\
\midrule
Airplane & 809 & 0.450 & 0.3815 & 1.68 & 4.05 & 0.710 & 0.6493 & 1.03 & 6.69 & \textbf{0.841} & \textbf{0.7637} & \textbf{0.87} & 5.77 \\
Bench & 363 & 0.477 & 0.3676 & 1.51 & 6.46 & 0.638 & 0.4559 & 1.22 & 7.34 & \textbf{0.793} & \textbf{0.6214} & \textbf{1.04} & 5.20 \\
Cabinet & 314 & 0.751 & 0.1905 & 1.88 & 5.61 & 0.793 & 0.2136 & 1.86 & 2.88 & \textbf{0.904} & \textbf{0.3599} & \textbf{1.50} & 3.45 \\
Car & 1499 & 0.623 & 0.2101 & 1.97 & 5.55 & 0.758 & 0.2895 & 1.82 & 4.34 & \textbf{0.831} & \textbf{0.3467} & \textbf{1.65} & 4.03 \\
Chair & 1355 & 0.598 & 0.2293 & 1.86 & 8.33 & 0.686 & 0.2693 & 1.70 & 7.89 & \textbf{0.835} & \textbf{0.4222} & \textbf{1.41} & 6.73 \\
Display & 219 & 0.699 & 0.2834 & 1.68 & 3.43 & 0.732 & 0.2893 & 1.69 & 2.51 & \textbf{0.898} & \textbf{0.4680} & \textbf{1.26} & 2.77 \\
Lamp & 463 & 0.417 & 0.2808 & 2.09 & 5.28 & 0.573 & 0.3840 & 1.71 & 5.56 & \textbf{0.787} & \textbf{0.6094} & \textbf{1.17} & 5.31 \\
Phone & 210 & 0.798 & 0.4844 & 1.19 & 1.59 & 0.831 & 0.5322 & 1.13 & 1.36 & \textbf{0.942} & \textbf{0.6755} & \textbf{0.90} & 1.44 \\
Rifle & 474 & 0.508 & 0.5962 & 1.18 & 2.90 & 0.699 & 0.7772 & 0.78 & 5.41 & \textbf{0.798} & \textbf{0.8529} & \textbf{0.66} & 4.50 \\
Sofa & 634 & 0.747 & 0.2234 & 1.81 & 5.15 & 0.807 & 0.2685 & 1.65 & 5.20 & \textbf{0.913} & \textbf{0.4161} & \textbf{1.44} & 4.27 \\
Speaker & 323 & 0.739 & 0.1593 & 2.26 & 5.51 & 0.773 & 0.1802 & 2.30 & 2.62 & \textbf{0.884} & \textbf{0.3063} & \textbf{1.77} & 3.39 \\
Table & 1701 & 0.574 & 0.2687 & 1.66 & 7.31 & 0.705 & 0.3213 & 1.50 & 6.81 & \textbf{0.848} & \textbf{0.4571} & \textbf{1.26} & 5.30 \\
Vessel & 387 & 0.558 & 0.3459 & 1.66 & 3.53 & 0.691 & 0.4913 & 1.36 & 3.98 & \textbf{0.836} & \textbf{0.6439} & \textbf{1.07} & 4.32 \\
\midrule
All & 8751 & 0.592 & 0.2843 & 1.77 & 5.80 & 0.718 & 0.3706 & 1.55 & 5.64 & \textbf{0.845} & \textbf{0.4992} & \textbf{1.29} & 4.89 \\
\bottomrule
\end{tabular}
\vspace{-0.25cm}
\end{table*}

We evaluate the decomposition on partial point clouds, which are common in real scans.

\noindent\textbf{Benchmark.}
The protocol of SuperFlex~\cite{superflex} uses objects in the ASE scenes~\cite{ase} as input and their ABO meshes~\cite{abo} as the ground truth, but the correspondence between them is not publicly available.
We therefore keep the ground truth and the evaluation code of this protocol and render partial point clouds from a few views of 468 ABO objects selected with its official split procedure.
All metrics are computed against the complete ABO meshes, so they also measure the recovery of the unobserved parts.
On this benchmark, the public model of SuperFlex reaches an IoU of 0.193, close to the 0.20 reported for the original protocol.

\noindent\textbf{Results.}
The three models trained on complete point clouds do not achieve high performance on this benchmark (Tab.~\ref{tab:supp_abo}), since they have not learned to fill the unobserved parts.
SuperFlex (robust)~\cite{superflex} addresses this with pseudo-labels, the decompositions obtained by per-shape optimization on the complete ABO meshes of its training objects.
It is trained on occluded ShapeNet inputs and then fine-tuned to predict these pseudo-labels from partial point clouds of ASE objects.
We instead fine-tune our final model for 1,000 epochs on ShapeNet, replacing half of the training inputs with occluded inputs, without changing the architecture or the losses.
In this fine-tuning, coverage-driven activation uses only the observed points, whereas the volume term uses the occupancy of the complete shape and thus also supervises the unobserved volume.
This model, Ours (robust), outperforms SuperFlex (robust) in all four metrics without pseudo-labels or ASE data.
It also keeps an IoU of 0.846 on complete ShapeNet inputs, on par with our final model.
On the ShapeNet test set occluded by the code of SuperFlex (Tab.~\ref{tab:supp_occluded}), which is independent of our view generation, Ours (robust) again outperforms SuperFlex (robust).

\section{Additional Results}
\label{sec:supp_additional}

\subsection{Per-Category Results}
\label{subsec:supp_category}
Tab.~\ref{tab:supp_category} reports the in-category results of Tab.~\ref{tab:shapenet} in the main paper for each of the 13 categories.
Our method achieves the highest IoU and F-score and the lowest $L_1$ in every category.
The number of primitives of our method varies with the structure of each category, with more primitives for categories with thin parts, such as chairs and airplanes, and fewer primitives for box-like categories, such as phones and displays.
In the categories where a prior method uses fewer primitives than our method, such as airplanes for SuperDec~\cite{superdec} and cabinets for SuperFlex~\cite{superflex}, its IoU is much lower than ours.

\begin{table}[t]
\centering
\small
\caption{\textbf{Additional metrics on ShapeNet.}
F@$x$ is the F-score at the distance threshold of $x$, and F@1\% is the F-score in the main paper.
Acc.\ and Comp.\ denote the accuracy and the completeness.}
\label{tab:supp_metrics}
\setlength{\tabcolsep}{2.7pt}
\begin{tabular}{l cc cc cc c}
\toprule
& \multicolumn{2}{c}{F-score$\uparrow$} & \multicolumn{2}{c}{$L_1$$\downarrow$} & \multicolumn{2}{c}{$L_2$$\downarrow$} & \\
\cmidrule(lr){2-3}\cmidrule(lr){4-5}\cmidrule(lr){6-7}
Method & F@1\% & F@2\% & Acc. & Comp. & Acc. & Comp. & NC$\uparrow$ \\
\midrule
SuperDec  & 0.2843 & 0.7034 & 1.68 & 1.85 & 0.046 & 0.053 & 0.794 \\
SuperFlex & 0.3706 & 0.7933 & 1.40 & 1.69 & 0.032 & 0.056 & 0.842 \\
Ours & \textbf{0.4992} & \textbf{0.8568} & \textbf{1.22} & \textbf{1.36} & \textbf{0.030} & \textbf{0.034} & \textbf{0.875} \\
\bottomrule
\end{tabular}
\vspace{-0.25cm}
\end{table}

\subsection{Additional Metrics}
\label{subsec:supp_metrics}
Tab.~\ref{tab:supp_metrics} reports the F-score at a larger distance threshold, the two directions of the Chamfer distance, and the normal consistency in the in-category setting.
Accuracy is the distance from the points sampled on the primitives to the input points, and completeness is the distance from the input points to the points sampled on the primitives.
$L_1$ and $L_2$ in Tab.~\ref{tab:shapenet} of the main paper are the averages of the accuracy and the completeness.
Our method achieves the best result in every metric.
Compared with SuperFlex, the improvement is larger in the completeness than in the accuracy, indicating that our primitives leave fewer parts of the input uncovered.

\begin{figure}[t]
\centering
\includegraphics[width=\linewidth]{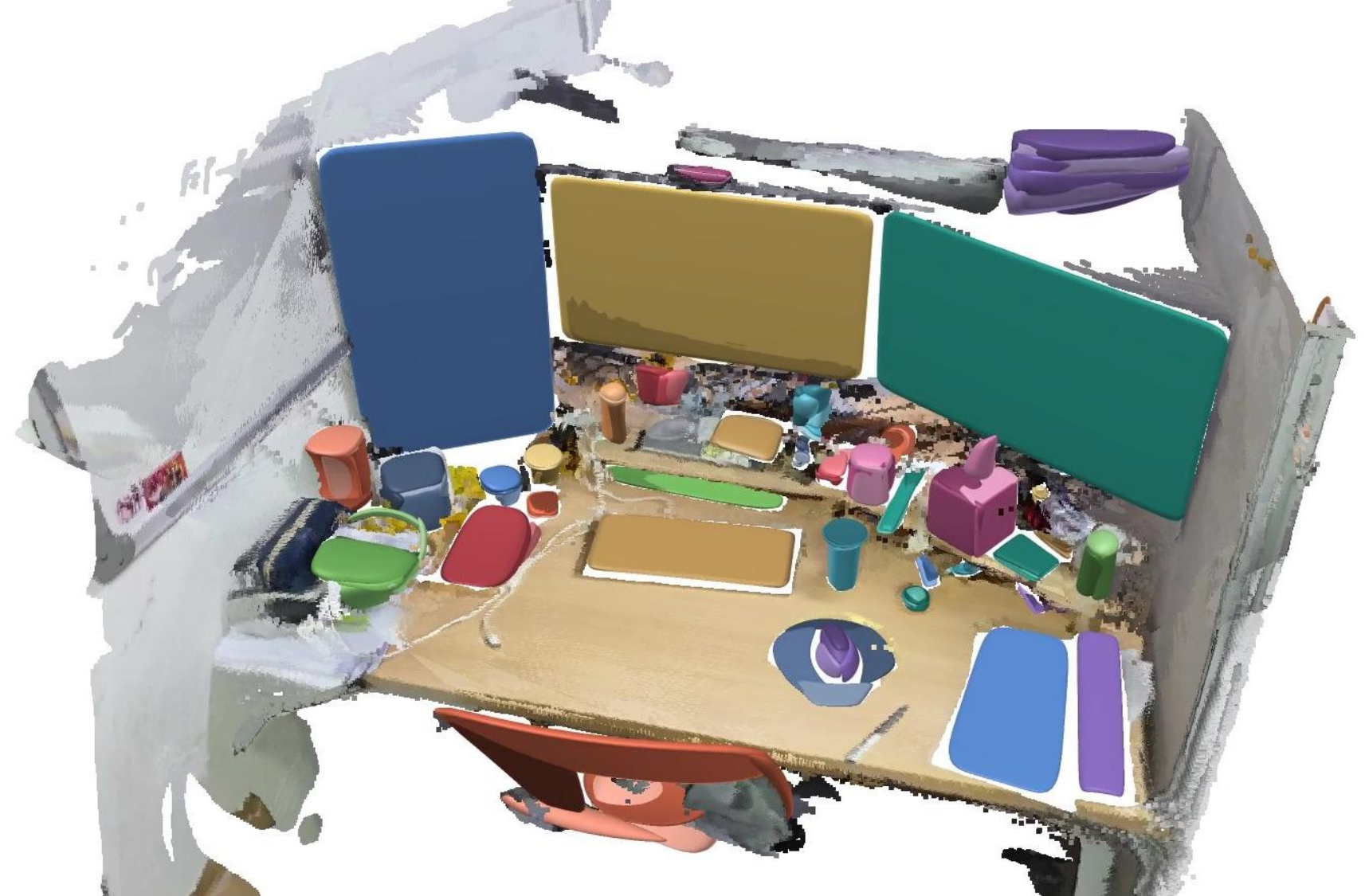}
\caption{\textbf{Decomposition of a scene captured in a casual video.}
The scene is reconstructed from a handheld phone video, and each segmented object is decomposed by Ours (robust), which is trained only on ShapeNet.
The primitives of the objects are shown on the reconstructed point cloud.}
\label{fig:supp_application_2}
\end{figure}

\subsection{Application to Casual Videos}
\label{sec:supp_video}
We apply our method to a desk scene captured in a short video with a handheld phone (Fig.~\ref{fig:supp_application_2}).
We reconstruct the scene from the video frames with VGGT~\cite{vggt}, detect the objects with Grounding DINO~\cite{groundingdino}, and track their masks across the frames with SAM~2~\cite{sam2}.
The points of each object are then decomposed by Ours (robust) of Sec.~\ref{sec:supp_partial}, which is trained only on ShapeNet, with a single forward pass.
Although the reconstructed points are noisy and cover only the observed surfaces, our method represents the objects on the desk, from the monitors and the keyboard to the cups and the mouse, with primitives that follow their shapes.

\subsection{Qualitative Results}
\label{subsec:supp_qualitative}
\begin{figure*}[t]
\centering
\includegraphics[width=\textwidth,height=0.94\textheight,keepaspectratio]{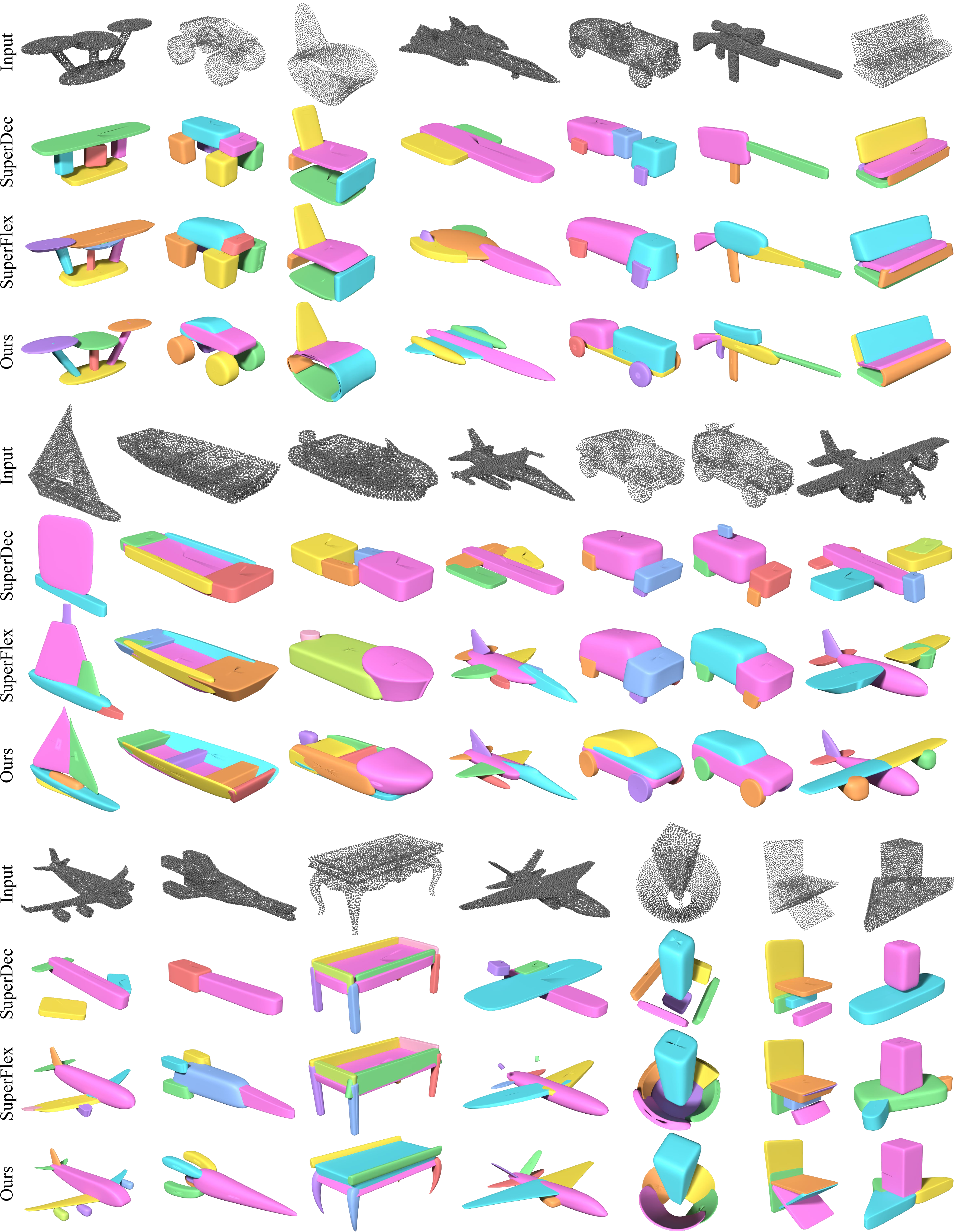}
\caption{\textbf{Additional qualitative comparison on ShapeNet.}
Each block shows the input point cloud and the decompositions of SuperDec, SuperFlex, and our method.}
\label{fig:supp_qualitative}
\end{figure*}

\begin{figure*}[t]
\centering
\includegraphics[width=\textwidth,height=0.94\textheight,keepaspectratio]{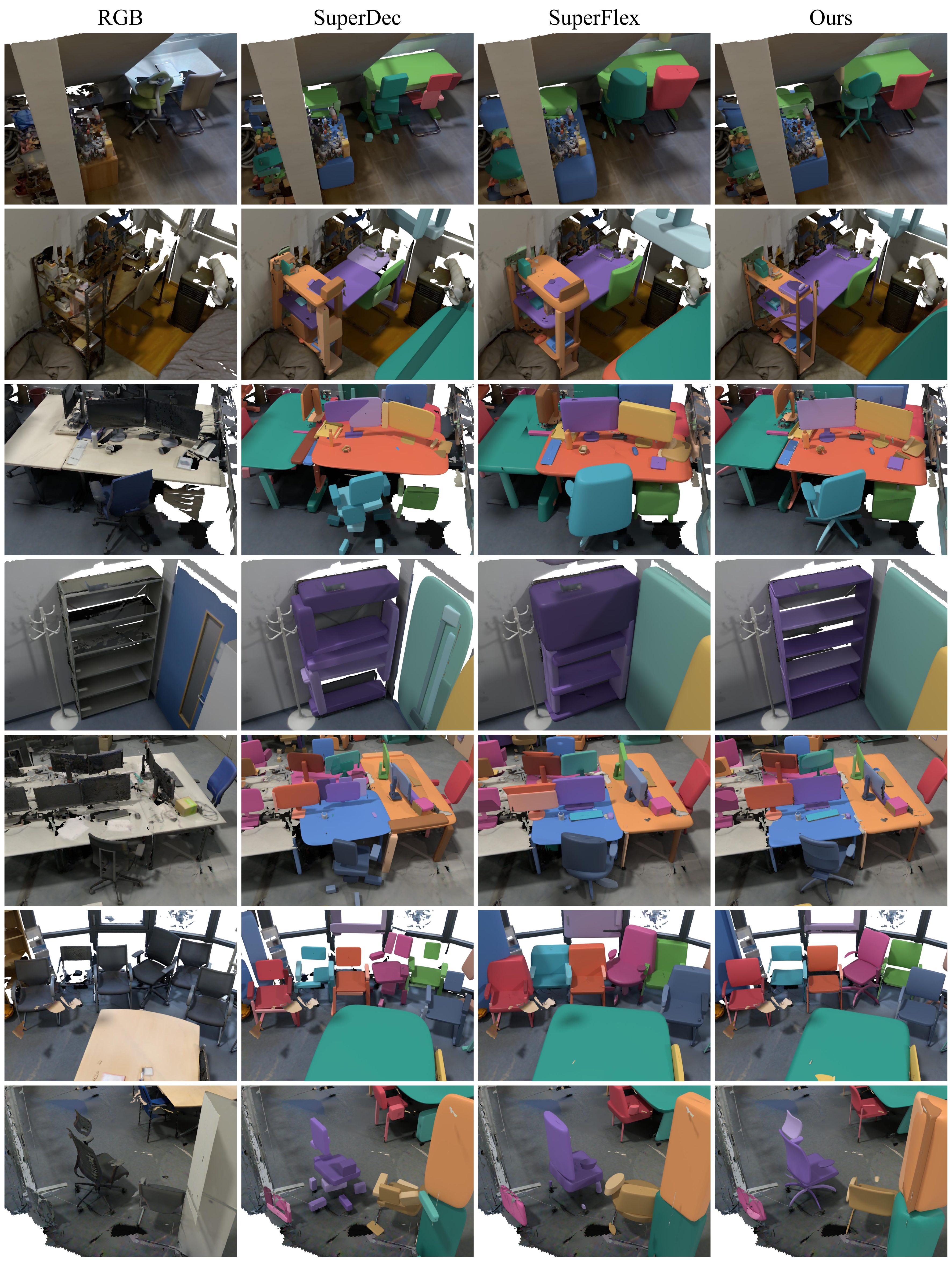}
\caption{\textbf{Additional qualitative comparison on ScanNet++ scenes.}
Each object is decomposed by the model trained on ShapeNet without retraining.}
\label{fig:supp_qualitative_scannetpp}
\end{figure*}

\begin{figure*}[t]
\centering
\includegraphics[width=\textwidth,height=0.94\textheight,keepaspectratio]{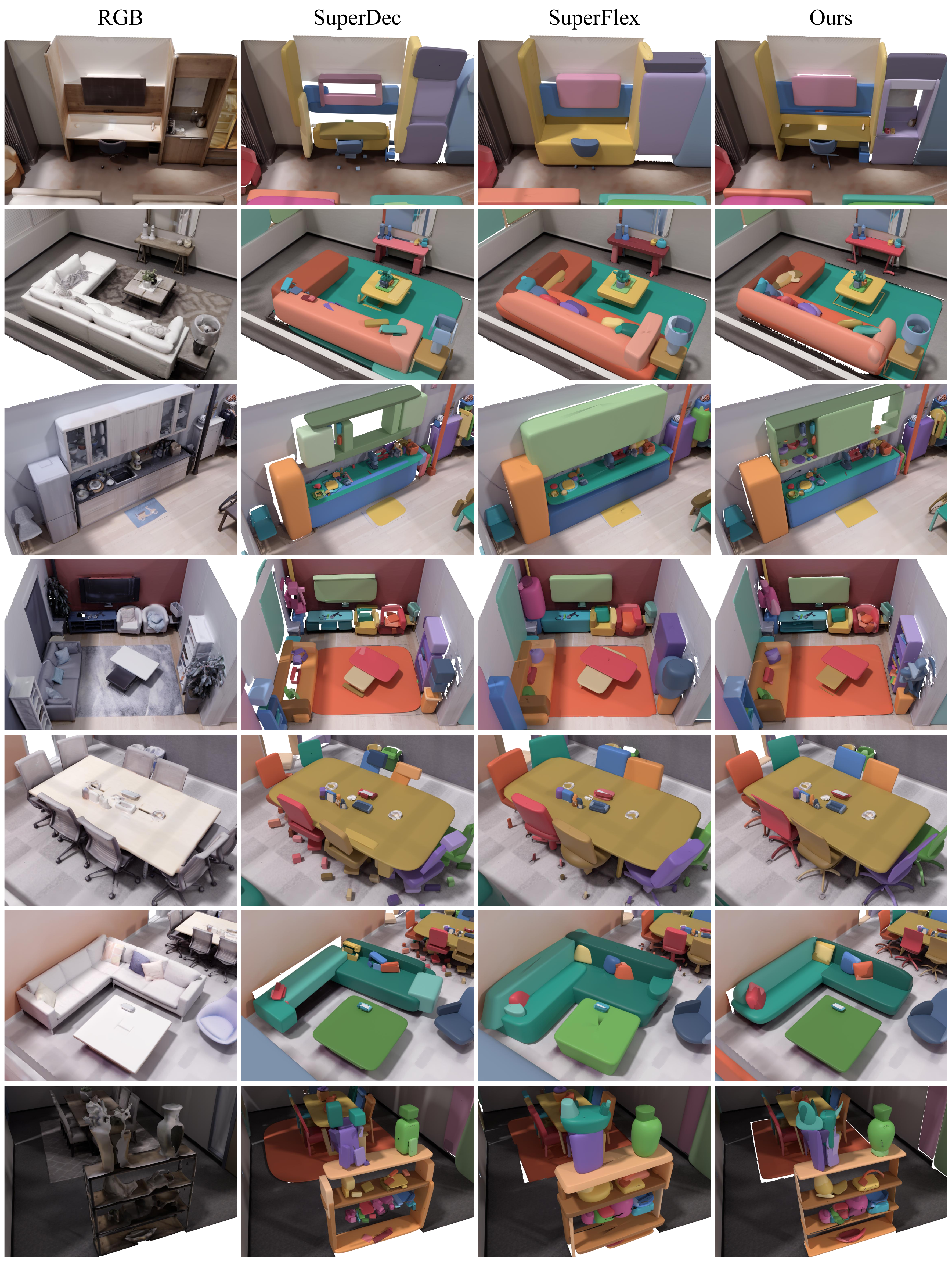}
\caption{\textbf{Additional qualitative comparison on Replica scenes.}
Each object is decomposed by the model trained on ShapeNet without retraining.}
\label{fig:supp_qualitative_replica}
\end{figure*}

Fig.~\ref{fig:supp_qualitative} shows additional decompositions on ShapeNet, where our method keeps a separate primitive active for each part, as in Fig.~\ref{fig:qualitative_results} of the main paper.
Figs.~\ref{fig:supp_qualitative_scannetpp} and~\ref{fig:supp_qualitative_replica} show additional decompositions of the scene objects in ScanNet++ and Replica by the model trained on ShapeNet without retraining.
SuperDec represents thin structures such as the legs and the bases of the office chairs with scattered primitives, and SuperFlex loses them.
Both methods also fill open structures such as the bookshelves and the cabinets with large primitives that deviate from the object surfaces.
In contrast, coverage-driven activation keeps the primitives of these thin parts active, so our method preserves these structures, as in Fig.~\ref{fig:scene_qualitative} of the main paper.

\section{Application to Physical Simulation}
\label{sec:supp_application}
\begin{figure*}[t]
\centering
\includegraphics[width=\textwidth,height=0.92\textheight,keepaspectratio]{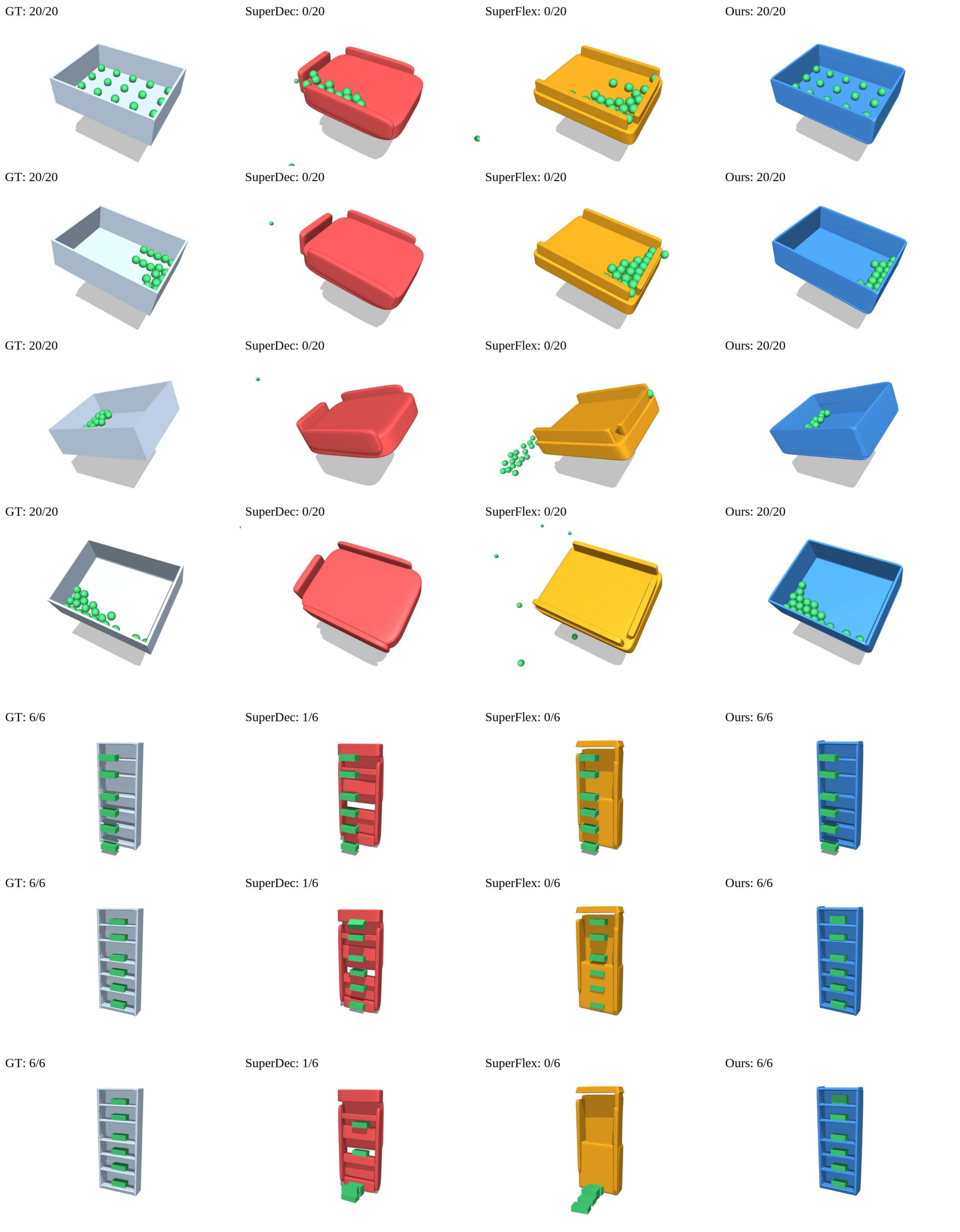}
\caption{\textbf{Physical simulation with the predicted primitives.}
The ground-truth mesh (GT) or the primitives of each method serve as the collision geometry of the object.
The upper four rows drop 20 balls into a container, and the lower three rows place 6 boxes on the shelves of a bookshelf.
The numbers count the balls that stay in the container and the boxes that stay on the shelves.}
\label{fig:supp_application}
\end{figure*}

In addition to the manipulation in the main paper, we examine whether the decomposition can replace the object in a physical simulation.
We use the predicted primitives as the collision geometry of the object in MuJoCo~\cite{mujoco} and compare the outcome with the simulation on the ground-truth mesh (Fig.~\ref{fig:supp_application}).
We drop 20 balls into a container and place 6 boxes on the shelves of a bookshelf, and count the objects that stay in the container or on the shelves.
SuperDec and SuperFlex fill the inside of the container and the space between the shelves with their primitives, so none of the balls stays in the container and most of the boxes do not stay on the shelves.
In contrast, our primitives preserve the thin walls of the container and the shelf boards, so all balls and boxes stay in place as on the ground-truth mesh.

